\pdfoutput=1
\documentclass{article}

\usepackage{microtype}
\usepackage{graphicx}
\usepackage{booktabs}
\usepackage{multirow}
\usepackage{array}
\usepackage{xcolor}
\usepackage{placeins}
\usepackage{hyperref}
\usepackage{xurl}

\usepackage[preprint]{icml2026}

\usepackage{amsmath}
\usepackage{amssymb}
\usepackage{amsthm}
\usepackage{mathtools}
\usepackage[capitalize,noabbrev]{cleveref}
\usepackage{enumitem}
\setlist{itemsep=0.5pt,topsep=1.5pt}

\theoremstyle{remark}

\crefname{remark}{Remark}{Remarks}

\definecolor{cpeerrl}{HTML}{E5A93A}
\definecolor{cspk}{HTML}{E9B658}
\definecolor{cfull}{HTML}{5A7FA6}
\definecolor{csolo}{HTML}{7FB5D9}
\definecolor{cindiv}{HTML}{4F5578}
\definecolor{cuntr}{HTML}{B0B0B0}
\definecolor{creader}{HTML}{121212}
\definecolor{cother}{HTML}{6E6A64}
\definecolor{cshared}{HTML}{506991}
\definecolor{cfulltext}{HTML}{4A6C91}
\definecolor{csolotext}{HTML}{53768D}
\definecolor{ink}{HTML}{121212}
\definecolor{muted}{HTML}{747474}
\definecolor{rule}{HTML}{DCDCDC}
\definecolor{stonefill}{HTML}{E6E6E6}
\definecolor{stoneline}{HTML}{B9B9B9}
\definecolor{cardfill}{HTML}{F7F7F7}
\definecolor{panelfill}{HTML}{F4F4F4}
\definecolor{slatefill}{HTML}{F0F0F0}
\definecolor{slateline}{HTML}{656565}
\definecolor{msgline}{HTML}{7B6AA0}
\definecolor{msgfill}{HTML}{F0EEF4}
\definecolor{ansline}{HTML}{506991}
\definecolor{ansfill}{HTML}{EAEDF2}
\definecolor{okfg}{HTML}{3E7550}
\definecolor{okbg}{HTML}{E8EEEA}
\definecolor{badfg}{HTML}{8B0000}
\definecolor{badbg}{HTML}{F1E0E0}
\definecolor{lossfill}{HTML}{EEEEEE}

\definecolor{comotext}{HTML}{B17B17}
\colorlet{heldhop}{okfg}
\colorlet{heldbg}{okbg}
\colorlet{inventedhop}{badfg}
\colorlet{inventedbg}{badbg}

\providecommand{\method}{CoMO}

\providecommand{\cmr}{CMR}
\providecommand{\methodlong}{Counterfactual Message Optimization}

\newcommand{\tabnotes}[1]{\par\vspace{2pt}{\raggedright\scriptsize #1\par}}

\icmltitlerunning{How to Train Your Swarm: Counterfactual Credit for Scalable Communication}

\begin{document}

\twocolumn[
  \icmltitle{How to Train Your Swarm: Counterfactual Credit for Scalable Communication}

  \begin{icmlauthorlist}
    \icmlauthor{Xuefei (Julie) Wang}{caltech}
    \icmlauthor{Yisong Yue}{caltech}
  \end{icmlauthorlist}

  \icmlaffiliation{caltech}{California Institute of Technology}
  \icmlcorrespondingauthor{Xuefei (Julie) Wang}{xwang3@caltech.edu}

  \icmlkeywords{language models, multi-agent reinforcement learning, communication,
    partial information, sub-agents, long context}

  \vskip 0.3in
]

\printAffiliationsAndNotice{}

\begin{figure*}[!t]
  \centering
  \includegraphics[width=\textwidth]{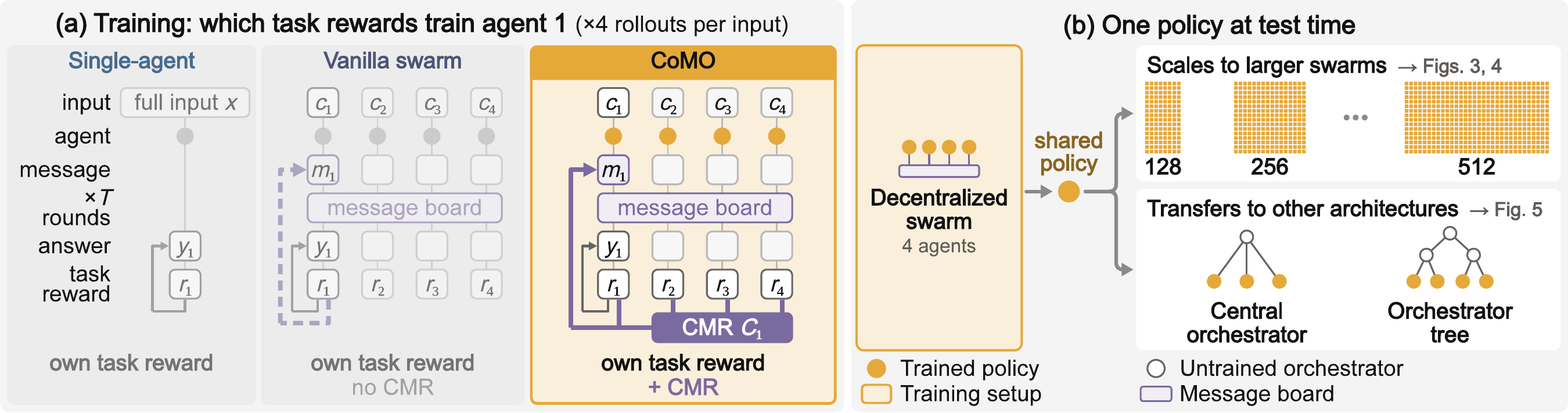}
  \vspace{-0.1in}
  \caption{\textbf{Overview of \method{} training and deployment.}
(a)~Conceptual comparison of training setups. Single-agent RL trains agents on complete inputs, whereas
vanilla swarm RL and \method{} train agents to communicate
and solve tasks from distributed partial inputs.
\method{} augments each
agent's own task reward with counterfactual message rewards (\cmr{}s)
when training message generation (optional board-gain residual omitted; \cref{alg:peerrl}).
(b)~The resulting policy is deployed zero-shot in larger
decentralized swarms (\cref{fig:beyond,fig:length}) and
orchestrated swarms (\cref{fig:deploy}).}
  \label{fig:overview}
\end{figure*}

\begin{abstract}
Agent swarms have demonstrated the ability to scale intelligence through parallel computation. In many systems, collaboration emerges from prompting or orchestrator training, and agents are rarely trained to communicate. We ask how much more effective swarms become when agents are post-trained to do so. To this end, we formulate counterfactual message rewards (\cmr{}s) that credit agents for helping others achieve higher task rewards.  By exploiting the conditional independence of messages within  each communication round, we show that a broad family of \cmr{}s induces the same expected message  policy gradient. This insight leads to \methodlong{} (\method{}), which estimates this gradient using the rollouts already sampled by standard approaches such as GRPO. We find that communication skills learned in small decentralized swarms transfer far beyond the training setting. A 27B model post-trained in swarms of just 4 agents generalizes zero-shot to inputs of up to 4 million tokens and to 512-agent swarms; on an unseen 4M-token reasoning task, it outperforms the strongest baseline by 13 points. The same model also improves orchestrated swarms zero-shot, yielding 4$\times$ the gains of orchestrator post-training on a distributed aggregation task. Our findings suggest that communication is a general capability that standard post-training leaves underdeveloped, and that post-training it directly benefits swarms well beyond the setting in which it was learned.
\end{abstract}

\section{Introduction}
\label{sec:intro}

Agent swarms have emerged as a powerful approach to scaling the problem-solving capabilities of LLMs through parallel computation~\citep{kimi2026,wideseek2026,cursorscaling2026}.
As agents explore different parts of a problem, they
acquire different information, and communication allows
them to build on one another's work, substantially
amplifying the benefits of parallel computation~\citep{park2026scaling}. While there has been promising progress in learning collaborative behavior~\citep{wideseek2026,maporl2025,optima2024,cosir2026,s3swarm2026}, many successful swarm architectures rely on prompted workers~\citep{rlm2025,cursorscaling2026,llmmapreduce2024} or trained orchestrators over frozen workers~\citep{kimi2026,toolorchestra2025,agentflow2025}, rather than explicitly optimizing for communication skills (\cref{tab:paradigms}).

In this paper, we ask: \textcolor{comotext}{\textit{Do swarms become more effective when agents are post-trained to communicate?}} Training agents to communicate raises a credit assignment problem. Standard post-training rewards agents for solving tasks, but not for helping others solve them. Take the question ``Where was the director of \emph{Inception} born?''. One agent reads that Christopher Nolan directed \emph{Inception}; another reads that Nolan was born in London. The first agent's message lets the second agent solve the task, so only the second agent is rewarded. Standard post-training thus gives no explicit incentive to send useful messages. Ideally, we would also reward agents for helping others solve tasks through their messages.

A natural way to quantify the contribution of a message is through counterfactual analysis: how much better do other agents perform when the message is different or absent? We refer to such measures as \textbf{counterfactual message rewards (\cmr{}s)}. Computing \cmr{}s directly, however, requires extra counterfactual rollouts for every message. We avoid this cost by exploiting the conditional independence of messages in our training setup, which makes different formulations of \cmr{}s yield the same expected gradient (\cref{fig:credit}). This equivalence leads to \textbf{\methodlong{} (\method{})}, which realizes \cmr{}-based post-training using the rollouts already sampled by GRPO, at no extra sampling cost for the \cmr{} term.

We find that communication skills learned in small, decentralized swarms generalize far beyond the training setting. A 27B model post-trained in swarms of just 4 agents communicating through a shared message board (\cref{fig:overview}) generalizes zero-shot to inputs of up to four million tokens and to 512-agent swarms (\cref{fig:beyond,fig:length}); on the unseen BABILong benchmark at four million tokens, it outperforms the strongest baseline by 13 points. Moreover, the learned communication skills transfer beyond decentralized swarms to orchestrated ones without further training. On a distributed aggregation task under a central orchestrator, \method{} workers give $4\times$ the gain of post-training the orchestrator alone (\cref{fig:deploy}).

We also examine how \cmr{}s change agent communication behavior. On distributed word counting, \method{} agents post local evidence rather than premature guesses or private scratch work (\cref{fig:mechanism}). Our findings suggest that communication is a generalizable capability that can be post-trained.

\section{Method}
\label{sec:method}

Two principles guide our method development. First, we seek
a generic way to reward useful communication without prescribing agent roles
or communication strategies. Second, we seek computationally
practical algorithms that integrate naturally with existing
post-training methods such as GRPO~\citep{grpo2024}. These principles motivate
our formulation of \cmr{}s and the
development of \method{}.

\subsection{Training Setup}
\label{sec:setting}
We train using a decentralized swarm of $G$ agents sharing a
policy $\pi_\theta$~\citep{paramshare2020}, without an orchestrator or specialized
roles. Each training
instance $x=(q,c_1,\dots,c_G)$ consists of a common task $q$ and disjoint partial inputs $c_1,\dots,c_G$. Each agent initially observes only its own partial input, creating a setting in which agents can benefit from sharing information (\cref{fig:overview}a).

The agents communicate over $T$ rounds through a shared message board. In round $t$, each agent $k$ generates a message $m_k^t \sim \pi_\theta(\cdot \mid q,c_k,m^{<t})$, where
$m^t=(m_1^t,\dots,m_G^t)$ denotes the joint messages in round $t$ and $m^{<t}$ denotes the history of messages from previous rounds. Messages are shared after all agents have generated their messages for the current round. Thus, messages within each round are conditionally independent given
$x$ and $m^{<t}$.
After $T$ rounds, each agent independently generates an answer $y_k \sim \pi_\theta(\cdot \mid q,c_k,m^{1:T})$ and receives a task reward $r_k=R(y_k)\in[0,1]$.

\subsection{Counterfactual Message Rewards}
\label{sec:cmr}
\begin{figure}[!t]
  \centering
  \includegraphics[width=\columnwidth]{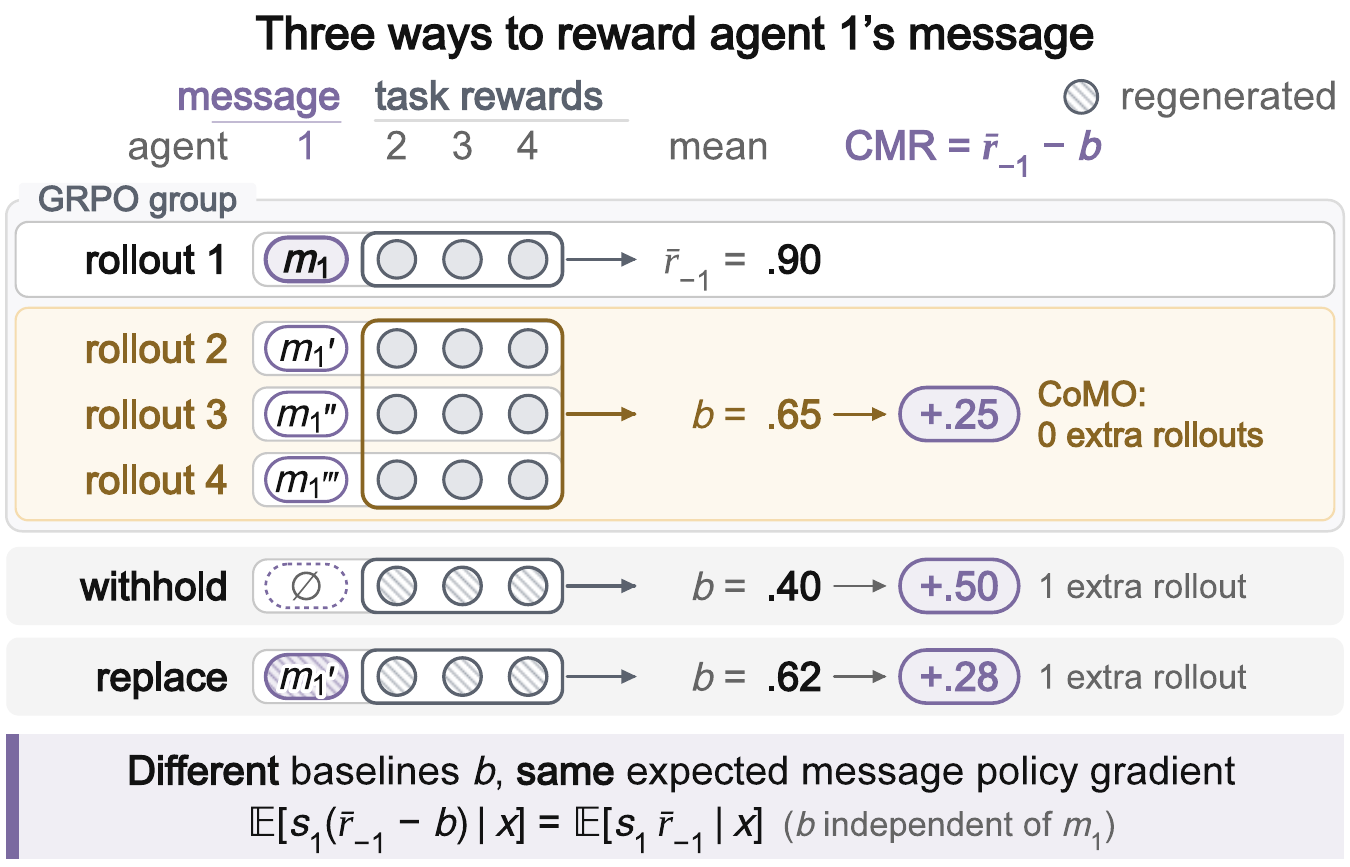}
\caption{\textbf{Different \cmr{}s induce the same expected
message policy gradient.}
Illustration for agent~1, where $\bar r_{-1}$ is the mean
task reward of agents 2--4. Each \cmr{} subtracts a baseline
$b$ from the factual $\bar r_{-1}$ in rollout~1.
\method{} reuses existing GRPO rollouts, in which all
messages are resampled (\cref{eq:cmr-loo}).
Withholding ($\varnothing$) or replacing $m_1$ holds other messages
fixed and requires additional peer-answer generations (1 extra rollout shown for a single sender, $O(G^2)$ per rollout across all $G$ senders; hatched, \cref{eq:cmr,app:cost}).
Primes denote different samples of $m_1$.
All three yield the same expected message policy gradient
before standardization and clipping (\cref{eq:cmr-gradient}).}
  \label{fig:credit}
\end{figure}

To train agents to communicate, we reward each message for how
much it helps other agents solve their tasks. Consider the
message $m_k^t$ that agent $k$ sends in round $t$, and let
$\bar r_{-k}=\frac{1}{G-1}\sum_{j\neq k}r_j$ be the mean task
reward of the other agents. Rewarding $m_k^t$ with $\bar r_{-k}$
alone does not isolate the contribution of that message, because
$\bar r_{-k}$ also depends on other factors, such as the
agents' own partial inputs and the other messages: other agents
may succeed without $m_k^t$, or fail in spite of it. We
therefore compare the expected value of $\bar r_{-k}$ under the
actual message (factual) with what it would have been had agent
$k$ communicated differently (counterfactual), holding all other
messages up to round $t$ fixed (\cref{fig:credit}). We define
the \cmr{} for $m_k^t$ as
\begin{equation}
    C_k^t =
    \mathbb{E}[\bar r_{-k}\mid x,m^{1:t}]
    - b_k^t(x,m^{<t},m_{-k}^t),
    \label{eq:cmr}
\end{equation}
where $b_k^t$ is the expected value of $\bar r_{-k}$
under a counterfactual intervention on $m_k^t$.
Both expectations are over subsequent communication
rounds and final answer generations.

Two natural counterfactuals are (i)~\emph{withholding} $m_k^t$, and (ii)~\emph{replacing} $m_k^t$ with a new sample from $\pi_\theta(\cdot\mid q,c_k,m^{<t})$. Any reference  distribution conditioned on $x$, $m^{<t}$, and $m_{-k}^t$, but independent of the realized $m_k^t$, defines a valid \cmr{}.
Estimating \cmr{}s by message replay is costly: for each message, the other $G{-}1$ agents must answer again (and later rounds must be regenerated), so each round of a rollout needs $O(G^2)$ extra generations (\cref{app:cost}). Training, however, needs only the expected policy gradient of a \cmr{}, not its value, and this gradient can be estimated without replay.

\subsection{A Practical \cmr{} Estimator}
\label{sec:credit-method}

A key insight is that the choice of counterfactual baseline $b_k^t$
affects the value of a \cmr{} but not its expected message
policy gradient (\cref{fig:credit,app:proof}). This allows us to construct a
computationally practical estimator of the common message policy gradient.

Let $s_k^t=\nabla_\theta\log
\pi_\theta(m_k^t\mid q,c_k,m^{<t})$ be the score
function of agent $k$'s message in round $t$.
By conditional independence within each round,
we have
$\mathbb{E}[s_k^t\mid x,m^{<t},m_{-k}^t]=0$.
For any counterfactual baseline $b_k^t$, we thus have
$\mathbb{E}[s_k^t b_k^t\mid x]=0$~\citep{coma2018,factorizedbaselines2018,
differencerewards2022,kuba2021settling}. This implies
\begin{equation}
    \mathbb{E}[s_k^t C_k^t\mid x]
    =\mathbb{E}[s_k^t\bar r_{-k}\mid x].
    \label{eq:cmr-equivalence}
\end{equation}
\textbf{Estimating from independent rollouts.} \cref{eq:cmr-equivalence} allows us to estimate the common
\cmr{} gradient directly using $\bar r_{-k}$, which can have high variance.
To address this, we compare $\bar r_{-k}$ across multiple
independent swarm rollouts of the same training instance.
Consider $N$ such swarm rollouts for
instance $x$,
and let $\bar r_{i,-k}$ denote $\bar r_{-k}$ in rollout $i$.
Using leave-one-out reward centering~\citep{rloo2024},
we construct a rollout-based \cmr{} estimator:
\begin{equation}
    \widehat C_{i,k} =
    \bar r_{i,-k}
    -\frac{1}{N-1}\sum_{\ell\neq i}\bar r_{\ell,-k}.
    \label{eq:cmr-loo}
\end{equation}
Since the second term is conditionally independent of
rollout $i$ given $x$, it contributes zero to the
expected message policy gradient~\citep{factorizedbaselines2018,
rloo2024,kuba2021settling}.
Combining with \cref{eq:cmr-equivalence} gives
\begin{equation}
    \mathbb{E}[s_{i,k}^t\widehat C_{i,k}\mid x]
    =\mathbb{E}[s_k^t C_k^t\mid x],
    \label{eq:cmr-gradient}
\end{equation}
where $s_{i,k}^t$ denotes the message score function
in rollout $i$.
We can therefore estimate the \cmr{} gradient from the rollouts
that standard approaches like GRPO already sample, without replaying any message (\cref{fig:credit}).\footnote{This is the same number of rollouts as vanilla GRPO with a group size of $GN$, which the \cmr{} estimator splits into $N$ swarm rollouts of $G$ agents that communicate with each other.}

\begin{algorithm}[t]
  \caption{\method{} for one training instance $x$}
  \label{alg:peerrl}
  \small
  \begin{algorithmic}[1]
    \REQUIRE Task rewards $r_{i,k}$ from $N$ swarm rollouts
      with $G$ agents; weights $\omega,\delta$;
      board-free rewards $\tilde r_{i,k}$ (if $\delta>0$)
    \STATE $A_{i,k} \gets
      (r_{i,k}-\mu_k)/(\sigma_k+\epsilon)$
      \COMMENT{Task advantage}
    \STATE $\bar r_{i,-k} \gets
      \frac{1}{G-1}\sum_{j\neq k}r_{i,j}$
    \STATE $\widehat C_{i,k} \gets
      \bar r_{i,-k}-\frac{1}{N-1}
      \sum_{\ell\neq i}\bar r_{\ell,-k}$
      \COMMENT{\cmr{} estimator}
    \STATE $A_{i,k}^{\mathrm{CMR}} \gets
      \widehat C_{i,k}/(\sigma_{-k}+\epsilon)$
      \COMMENT{\cmr{} advantage}
    \STATE $D_{i,k} \gets
      (r_{i,k}-\mu_k)-(\tilde r_{i,k}-\tilde\mu_k)$
      \textbf{if} $\delta>0$ \textbf{else} $0$
    \STATE $A_{i,k}^{\mathrm{ans}} \gets
      A_{i,k}+\delta D_{i,k}$
      \COMMENT{Final answer}
    \STATE $A_{i,k}^{\mathrm{msg}} \gets
      A_{i,k}^{\mathrm{ans}}+\omega A_{i,k}^{\mathrm{CMR}}$
      \COMMENT{All messages}
    \STATE Update $\pi_\theta$ using the clipped GRPO
      objective (\cref{app:training-objective}) with the corresponding advantages
  \end{algorithmic}
\end{algorithm}

\subsection{The \method{} Algorithm}
\label{sec:algorithm}

Our method, \method{}, is described in \cref{alg:peerrl}. We build on GRPO, modifying only how advantages are computed and assigned to messages and final answers.

We compute two types of advantages. The task advantage $A_{i,k}$ is obtained by
standardizing agent $k$'s task rewards $r_{i,k}$ across the $N$
rollouts (Line 1), where $\mu_k$ and $\sigma_k$ denote
their population mean and standard deviation
($\epsilon>0$ is a small constant).
The \cmr{} advantage $A_{i,k}^{\mathrm{CMR}}$ is obtained
by computing the \cmr{} estimator from \cref{eq:cmr-loo}
(Lines 2--3) and dividing it by $\sigma_{-k}+\epsilon$, where
$\sigma_{-k}$ is the population standard deviation of $\bar r_{i,-k}$ (Line 4).
We can also compute an optional board-gain residual
$D_{i,k}$ (Line 5), which rewards a final answer for how much
better it scores with the message board than without it (see below).

Each token gets credit for the rewards it can affect. A final
answer affects only its agent's own task reward, so it gets the
task advantage plus the board-gain residual weighted by $\delta$
(Line 6). A message also affects the other agents' task rewards,
so it additionally gets the \cmr{} advantage weighted
by $\omega$ (Line 7). Vanilla swarm RL is $\omega=\delta=0$.

\textbf{Connection to shared swarm rewards.}
A natural alternative, which we test as an ablation
(\cref{tab:ablation}), trains every message and answer on the
swarm's total task reward, $J(\theta)=\mathbb{E}[\sum_j r_j]$.
Since final answers are generated independently given
$x$ and $m^{1:T}$, an answer cannot change the other agents'
task rewards, and the policy gradient of $J$
factorizes~\citep{factoredpg2021} as
\begin{equation}
    \nabla_\theta J =
    \mathbb{E}\left[
        \sum_{k,t}s_k^t\sum_j r_j
        +\sum_k s_k^y r_k
    \right],
    \label{eq:factored}
\end{equation}
where $s_k^y$ is the score function of agent $k$'s final
answer. By \cref{eq:cmr-equivalence}, the credit of
\method{}, $r_k+(G-1)C_k^t$ for messages and $r_k$ for
final answers, has the same expected policy gradient as the
shared swarm reward, but with less noise: answers receive only
their own task reward, and the other agents' task rewards enter
through the \cmr{}~\citep{kuba2021settling}
(\cref{app:proof}).
In practice, \method{} standardizes the \cmr{} advantage on its
own and replaces the fixed weight $G-1$ with a tunable weight
$\omega$ (\cref{alg:peerrl}).

\textbf{Optional board-gain residual.}
To reward effective use of received information, we generate
an additional answer without the message board and compute
the difference in task rewards, each centered across rollouts
(Line 5; \cref{app:delta-term}).
Setting $\delta{=}0$ avoids these generations ($1.56\times$ decoded training tokens at $\delta{=}1$; \cref{tab:train-cost}) and keeps most of the gain,
but $\delta{=}1$ adds a further gain (\cref{tab:ablation}), so we use it by default.

\section{Experimental Setup}
\label{sec:setup}

\textbf{Tasks.}
We train on three task families requiring different forms of
communication among agents with partial inputs.

\begin{itemize}[leftmargin=*,itemsep=2pt,topsep=2pt]
    \item \textbf{Word counting}~\citep{ruler2024}.
    Identify the 10 most frequent words among $2{,}400$
    words (${\approx}9$k tokens). Some words are frequent
    in one agent's part but rare overall, so agents must
    pool their counts.
    \item \textbf{LongMemEval}~\citep{longmemeval2024}.
    Identify and integrate relevant evidence distributed
    across conversational sessions (${\approx}16$k tokens).
    \item \textbf{GraphWalks}~\citep{graphwalks2025}.
    Graph traversal queries on distributed edge
    lists (1.4k edges, ${\approx}28$k tokens).
\end{itemize}

We hold out BABILong qa2~\citep{babilong2024},
which requires reasoning over two supporting facts embedded
in long documents (32k to 4M tokens), to evaluate
generalization to an unseen task. See \cref{app:tasks}
for details.

\textbf{Model and training.}
We post-train Qwen3.8-27B~\citep{qwen38_2026}
(262k context window) using rank-64 LoRA~\citep{lora2022}
for 150 steps on a mixture of the three training tasks.
At training scale, all tasks fit within a single context window.
We train with just 4 agents ($G{=}4$), one communication
round ($T{=}1$),\footnote{Training with more than one round
($T{>}1$) also works: see \cref{tab:pointer-27b} in the appendix
for $T{=}3$ training on a synthetic 3-hop task.}
and 4 swarm rollouts per instance ($N{=}4$),
with $\omega{=}\delta{=}1$ unless otherwise specified (effective
\cmr{} weight $\frac{N}{N-1}\omega$; \cref{app:proof}).
All three training tasks share a single task-agnostic message prompt, and zero-shot $T'{=}5$ GraphWalks and unseen BABILong evaluations use task-specific instructions that are the same for all policies, the untrained model included (\cref{tab:task-settings,app:prompts}).
We disable thinking mode for messages and explicitly
prompt reasoning for final answers (\cref{app:impl}).

\textbf{Baselines.}
Our main comparisons are against (\cref{fig:overview}a):
\begin{itemize}[leftmargin=*,itemsep=1pt,topsep=2pt]
    \item \textbf{Untrained}: no
    additional post-training.
    \item \textbf{Single-agent RL}: post-training on
    complete inputs without communication.
    Each GRPO group holds 16--17 answers, to match the
    generated-token budget of the swarm's $GN{=}16$ answers
    and messages (\cref{app:impl}).
    \item \textbf{Vanilla swarm RL}: post-training in the
    same swarm setting using only each agent's own task reward.
\end{itemize}
We additionally compare against shared swarm rewards in
our ablations and PARL-style orchestrator RL~\citep{kimi2026}
in orchestrated swarms. All these approaches
use the same base model, task mixture, and training schedule.
For million-token inputs, we also include the released 14B RL-trained
MemAgent~\citep{memagent2025} and a 27B Recursive Language Model scaffold
(RLM;~\citealp{rlm2025}) in their native configurations
(\cref{app:1m}).

\begin{figure*}[t]
  \centering
  \includegraphics[width=\textwidth]{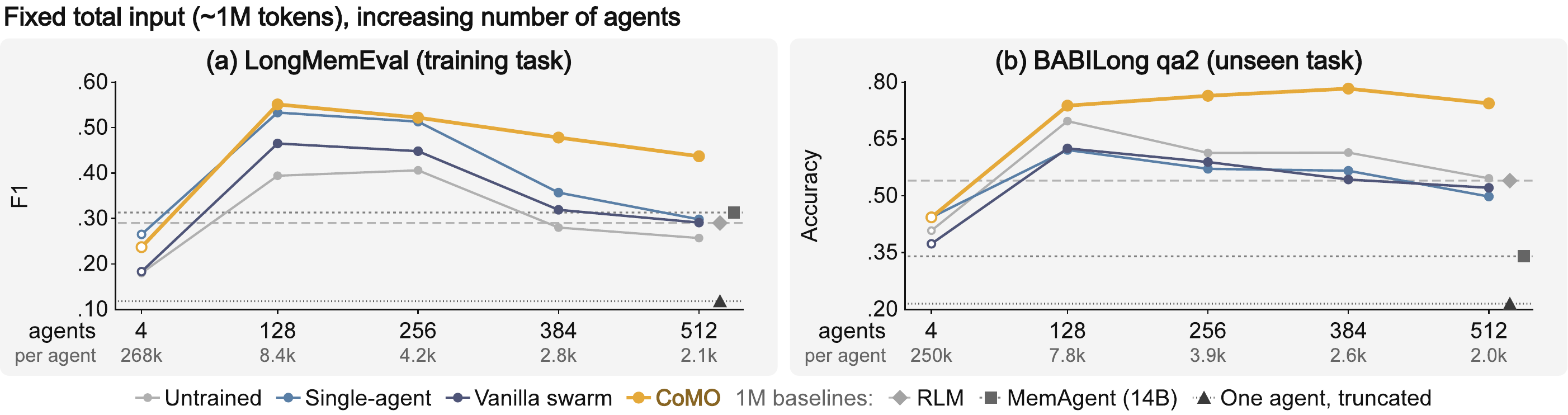}
  \vspace{-0.2in}
    \caption{\textbf{Fixed total input, with increasing swarm size (and decreasing context per agent).} Zero-shot swarms of
      $G'{=}4, 128\text{--}512$ agents; each 27B policy trains at $G{=}4$ on 9k--28k-token inputs.
      (a)~LongMemEval (held-out test split of a training task; ${\approx}502$ sessions, ${\approx}1.1$M tokens; F1, $n{=}71$). (b)~Unseen BABILong qa2 (accuracy, $n{=}100$). Flat lines:
      RLM, RL-trained 14B MemAgent, and one untrained agent that reads only the first 226k/228k tokens (\cref{app:1m}). Hollow marks ($G'{=}4$): shards truncated to fit the per-agent window.}
    \label{fig:beyond}
\end{figure*}
\begin{figure*}[t]
  \centering
  \includegraphics[width=\textwidth]{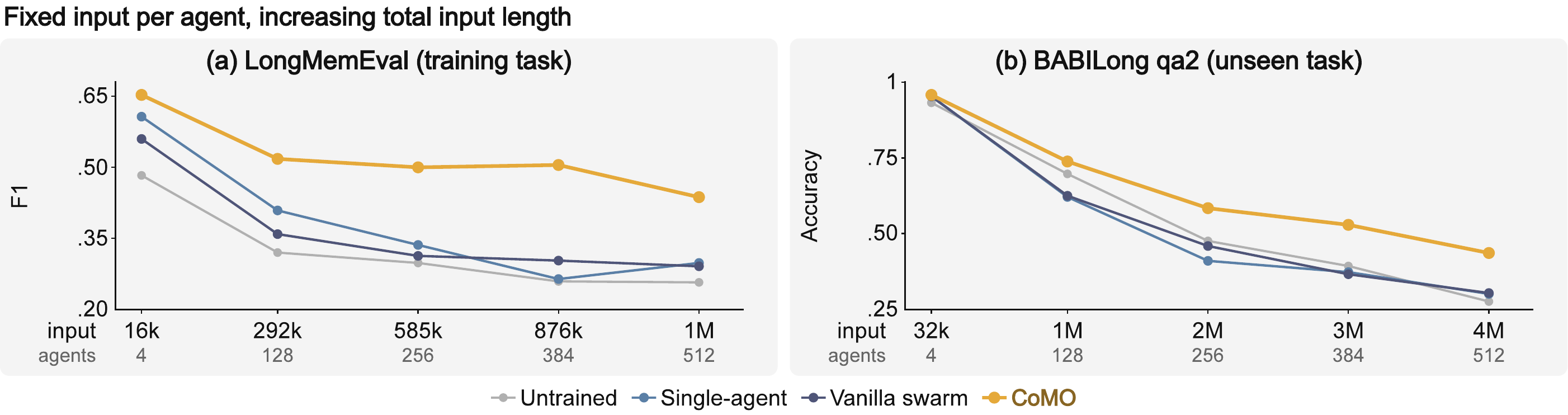}
  \vspace{-0.2in}
    \caption{\textbf{Fixed input per agent, with increasing input length and swarm size.} Policies and metrics as in \cref{fig:beyond}.
      (a)~LongMemEval (held-out test split; one distractor session/agent, 16k to 1M, \cref{tab:credit-summary}). (b)~Unseen BABILong qa2 (8k tokens/agent, 32k to 4M).}
    \label{fig:length}
\end{figure*}

\textbf{Evaluation settings.}
Because all agents share $\pi_\theta$, we evaluate the trained
policy without retraining across five aspects of generalization
(primes denote test-time values):
swarm size ($G'{\leq}512$),
communication rounds ($T'{\leq}5$; e.g., $T'{=}5$ for multi-hop
GraphWalks queries),
input length (up to 4M tokens),
architecture (orchestrated swarms with a central orchestrator
or an orchestrator tree), and task (unseen BABILong).

We report the mean task reward across answering agents
in decentralized swarms and the root orchestrator's
reward in orchestrated swarms. All task rewards are
programmatically verified and take values in $[0,1]$
(\cref{app:tasks,app:eval}).

\section{Experimental Results}
\label{sec:results}

\subsection{Effectiveness of Communication Post-Training}
\label{sec:in-domain}

\begin{table}[!t]
  \caption{\textbf{Post-training for communication improves 4-agent decentralized swarms across all three task families.}
    27B policies, all tested in the same 4-agent swarm ($n{=}150$ on word counting, $n{=}200$ on $T'{=}5$ GraphWalks, $n{=}71$ on LongMemEval). 3-seed means.}
  \label{tab:g4-main}
  \centering
  \small
  \renewcommand{\arraystretch}{1.15}
  \setlength{\tabcolsep}{0pt}
  \begin{tabular*}{\columnwidth}{@{\extracolsep{\fill}}lcccc@{}}
    \toprule
    Task          & Untrained & Single-agent & Vanilla swarm & \textbf{\method{}} \\
    \midrule
    Word counting & .450      & .607         & .514          & \textbf{.806} \\
    LongMemEval   & .483      & .607         & .560          & \textbf{.653} \\
    GraphWalks    & .668      & .724         & .746          & \textbf{.778} \\
    \bottomrule
  \end{tabular*}
\end{table}

\cref{tab:g4-main} shows the performance of decentralized swarms
of 4 agents ($G'{=}G{=}4$), the same setting as during
training (\cref{fig:overview}a). GraphWalks runs $T'{=}5$ rounds so that
agents can follow paths of up to five hops across shards. \method{} consistently  outperforms baselines on all three
tasks.

Single-agent RL is the stronger baseline on word counting
and LongMemEval. Vanilla swarm RL is more competitive on
GraphWalks, where sharing information can also benefit the
sender by eliciting useful information in later rounds.
\Cref{sec:messages-audit} examines the messages behind these
gaps on word counting.

\begin{figure*}[t]
  \centering
  \includegraphics[width=\textwidth]{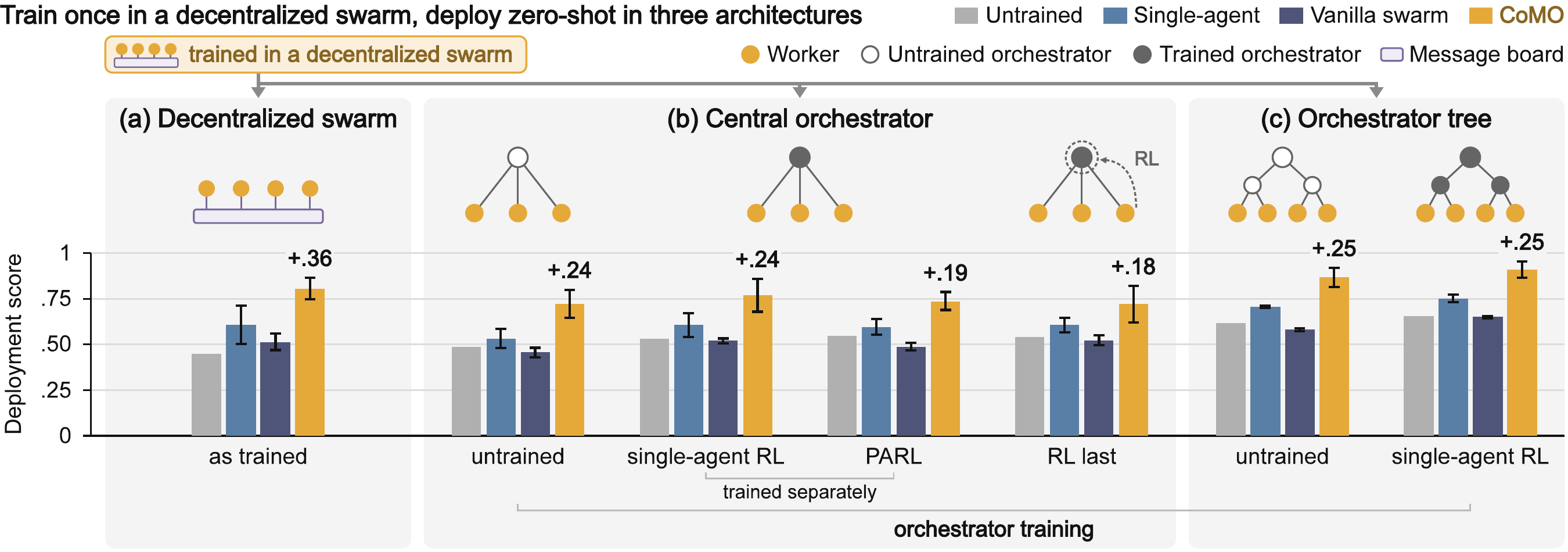}
  \vspace{-0.15in}
  \caption{\textbf{Zero-shot transfer across swarm architectures.}
Results on word counting with the 27B model ($n{=}150$).
\method{} workers trained in (a)~a four-agent decentralized
swarm replace untrained workers without further training in
two orchestrated swarms: (b)~a central orchestrator over four workers and (c)~a three-level orchestrator
tree ($8{\to}4{\to}1$; schematic icons above bars; setup in \cref{app:eval}). Scores are averaged across agents in (a) and
computed on the root orchestrator's answer in (b,c).
Numbers above \method{} bars indicate paired gains over
untrained workers in the same architecture.
Orchestrator variants include \emph{untrained},
\emph{single-agent RL}, and \emph{PARL}, all independent
of \method{} training.
\emph{RL last} applies orchestrator RL over
frozen worker policies.}
  \label{fig:deploy}
\end{figure*}

\subsection{Generalization Across Swarm Sizes and Context Lengths}
\label{sec:beyond}\label{sec:deploy-scale}

We next investigate whether communication skills learned in
swarms of just four agents ($G{=}4$) generalize zero-shot to
swarms up to $128\times$ larger ($G'{=}512$).
Scaling the swarm fundamentally changes the communication
problem: information becomes more distributed, and each
agent must identify and integrate relevant information from
hundreds of messages rather than just three.
Remarkably, communication skills learned in 4-agent
swarms yield increasingly large benefits when deployed
zero-shot in swarms of hundreds, even on a
task never encountered during training.

We evaluate on LongMemEval and the held-out BABILong qa2
under two scaling regimes. With a fixed total input,
each agent observes an increasingly smaller fraction of a
1M-token input (\cref{fig:beyond}). With a fixed input
per agent, the total problem size grows with the swarm,
up to 4M tokens (\cref{fig:length}).
Full numerical results are provided in \cref{tab:credit-summary}.

\textbf{Scaling with fixed total input.}
As a 1M-token input is split across more agents, each agent
reads a shorter shard but a more crowded message board
(\cref{fig:beyond}). Baseline swarms break down under this
load. On LongMemEval, they collapse beyond 256 agents to the
level of the RLM and MemAgent references, whereas \method{}
retains most of its performance and leads the strongest
competing swarm by 14 percentage points at 512 agents. Single-agent
RL keeps pace at moderate swarm sizes (128--256 agents), where
per-agent input lengths resemble those seen during its
post-training. On the unseen BABILong, neither single-agent RL
nor vanilla swarm RL improves on the untrained swarm, and all
three decline as the swarm grows. \method{} instead maintains
its accuracy from 128 to 512 agents; at 512 agents, it
outperforms the strongest competing swarm and a 40-turn RLM
by $\sim$20 percentage points (\cref{tab:credit-summary,app:1m}).

\textbf{Scaling with fixed input per agent.}
The benefits of communication post-training grow as the
swarm tackles larger problems (\cref{fig:length}).
On LongMemEval, \method{} holds its score as the input
triples from 292k to 876k tokens, while the baselines fall
toward the level of the untrained swarm; its lead over the
strongest baseline reaches 20 percentage points. On the
unseen BABILong, all policies perform comparably at 32k
tokens but diverge as the input grows: every swarm declines,
and \method{} declines the slowest, leading the strongest
baseline by 13 percentage points at 4M tokens.

\subsection{Generalization to Orchestrated Swarms}
\label{sec:modular}

We next test whether agents trained in a decentralized swarm
become better workers in orchestrated swarms without further
training.

\textbf{Zero-shot transfer across swarm architectures.}
We deploy \method{} workers in two orchestrated swarms:
a central orchestrator that queries four workers over two
rounds (\cref{fig:deploy}b), and a three-level orchestrator tree
(cf.\ \citealp{cursorscaling2026}; here $8{\to}4{\to}1$)
with eight leaf workers (\cref{fig:deploy}c).
Under an untrained orchestrator, they keep about two thirds
of their gain over untrained workers in the decentralized
swarm they were trained in (\cref{fig:deploy}a).
Here an untrained model writes the final answer, so the gain
reflects better messages, not better answers.
Most of the gain remains under each trained orchestrator.
The baselines transfer far less: vanilla swarm RL workers,
trained in the same decentralized swarm, are no better than
untrained workers under any orchestrator, and single-agent RL
workers yield less than half the gain of \method{} workers.

\begin{table}[t]
\caption{\textbf{Ablations of reward components and credit assignment.}
27B, 3-seed means; training tasks as in \cref{tab:g4-main}; BABILong at 512k tokens ($n{=}100$).}
  \label{tab:ablation}
  \centering
  \small
  \renewcommand{\arraystretch}{1.15}
  \setlength{\tabcolsep}{2pt}
  \begin{tabular}{@{}lcccc@{}}
    \toprule
                & \multicolumn{3}{c}{Training tasks ($G'{=}4$)} & Unseen task \\
    \cmidrule(lr){2-4}\cmidrule(l){5-5}
    Credit rule ($\omega,\delta$) & {\scriptsize\shortstack{Word\\counting}} & {\scriptsize\shortstack{LongMem-\\Eval}} & {\scriptsize\shortstack{Graph-\\Walks}} & {\scriptsize\shortstack{BABILong\\($G'{=}64$)}} \\
    \midrule
    \textbf{\method{}}\,{\scriptsize$(1,1)$} & \textbf{.806} & \textbf{.653} & \textbf{.778} & \textbf{.787} \\
    Zero-decode \method{}\,{\scriptsize$(1,0)$} & .743 & .617 & .769 & .760 \\
    \midrule
    Vanilla swarm\,{\scriptsize$(0,0)$} & .514 & .560 & .746 & .691 \\
    Board-gain residual\,{\scriptsize$(0,1)$} & .605 & .561 & .724 & .719 \\
    Shared swarm reward   & .671 & .562 & .729 & .746 \\
    \bottomrule
  \end{tabular}
\end{table}

\textbf{Post-training workers versus orchestrators.}
Under the same training schedule, post-training the workers
helps more than post-training the orchestrator with PARL-style
RL~\citep{kimi2026}: 24 versus 6 percentage points under the
central orchestrator (\cref{fig:deploy}b).
The two are complementary: both orchestrated swarms score
highest with a trained orchestrator over \method{} workers
(\cref{fig:deploy}b,c).
Orchestrator RL on top of frozen \method{} workers
(\emph{RL last}) helps mainly with the workers it was trained
with.

\subsection{Credit-Assignment Ablations}
\label{sec:credit}

\begin{figure}[!t]
  \centering
  \includegraphics[width=\columnwidth]{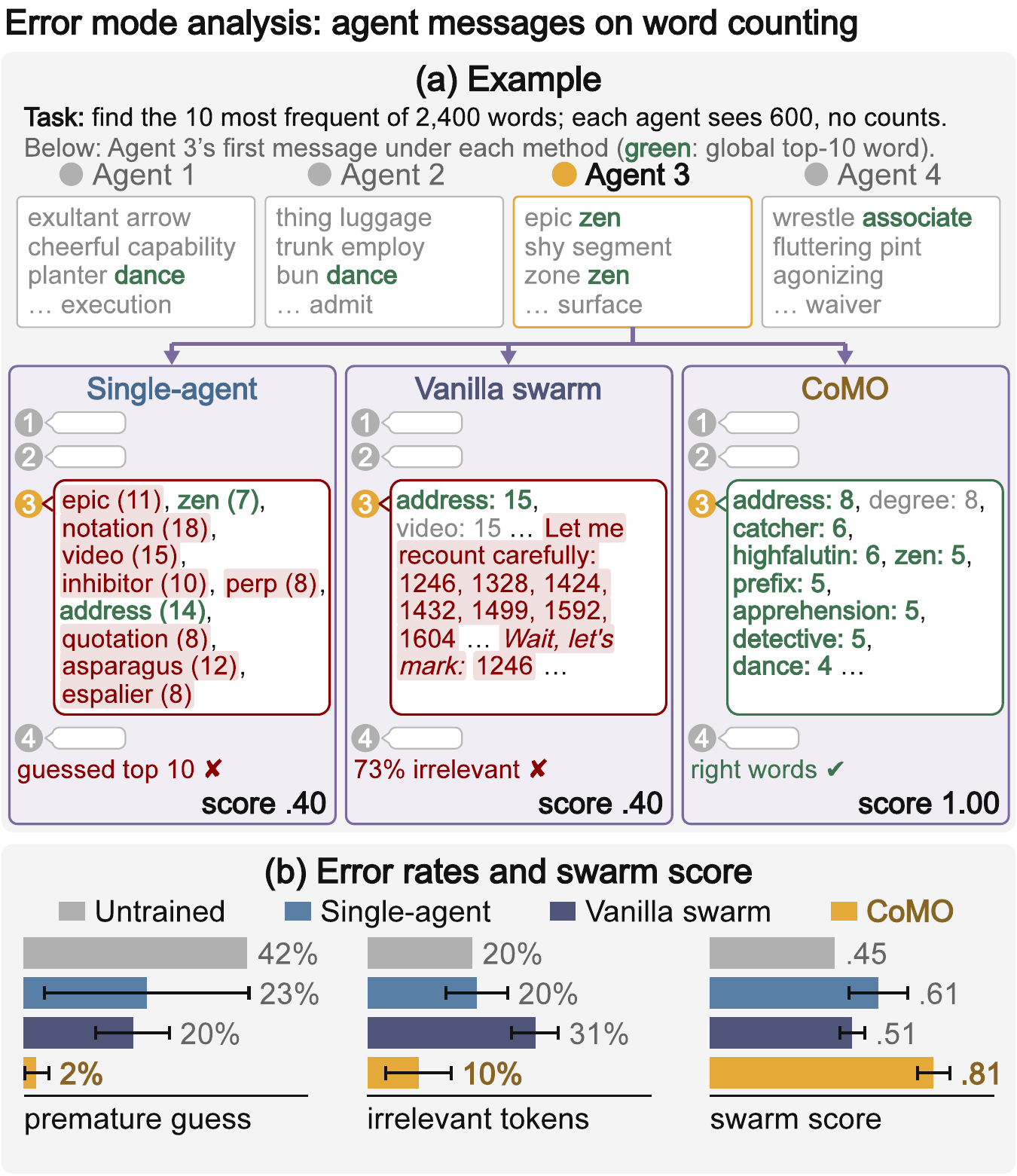}
  \caption{\textbf{\method{} reduces premature guesses and
irrelevant tokens in communication.}
Four-agent word counting, 27B.
(a)~Example input shards (${\approx}600$ numbered words each), agent~3's message $m_3^1$, and swarm score.
(b)~Share of messages that are premature guesses, share of message
tokens in recount self-talk or index tallies (\emph{irrelevant tokens}),
and swarm score ($n{=}150$, $600$ messages/seed).}
  \label{fig:mechanism}
\end{figure}

\Cref{tab:ablation} compares five credit assignment schemes
across the three training tasks and the unseen BABILong task.

\textbf{Contribution of \cmr{}s and the board-gain residual.}
Zero-decode \method{} ($\omega{=}1,\delta{=}0$) recovers
most of the gains over vanilla swarm RL across all four
tasks without requiring additional generations during
training. The board-gain residual alone
($\omega{=}0,\delta{=}1$) is less effective, but yields
further improvements when combined with \cmr{}s ($\omega{=}1,\delta{=}1$).

\textbf{Comparison with shared swarm rewards.}
The last row tests whether rewarding collective success is enough.
It assigns the swarm's mean task reward to both messages and final answers.
Before standardization and up to scale, this reward has the same
expected gradient as the \method{} credit $r_k{+}(G{-}1)C_k^t$
(\cref{sec:algorithm}): it gives the same incentive, but assigns
the credit differently. It credits
each final answer with the other agents' task rewards, which give
the answer no expected gradient but can add variance
(\cref{app:proof}); on messages, it fixes their weight at $G{-}1$
instead of standardizing them separately and tuning $\omega$.
It trails zero-decode \method{} on all four tasks and recovers most
of that method's gain over vanilla swarm RL only on word counting
and BABILong (\cref{tab:ablation}).
Thus, communication post-training needs not only an incentive
for collective success but also the right credit assignment.

\begin{table*}[!t]
  \caption{\textbf{Comparison of agent swarm paradigms.}
    \emph{Trains workers}: the workers that read the input are trained (orchestrator RL trains only the orchestrator).
    \emph{Role-free, partial input}: interchangeable copies of one policy, each with its own part of the input
    (not fixed roles, and not one input shared by all).
    \emph{Message credit}: what sets the reward of a message (\method{} uses sibling GRPO rollouts, with no replay).
    \emph{Swarm size}: agents per swarm in training $\to$ largest swarm tested zero-shot with the trained policy
    ($\times$: no or not tested; ---: not applicable).}
  \label{tab:paradigms}
  \centering
  \small
  \renewcommand{\arraystretch}{1.1}
  \setlength{\tabcolsep}{0pt}
  \newcommand{\y}{\textcolor{okfg}{$\checkmark$}}
  \newcommand{\Y}{\textcolor{okfg}{$\boldsymbol{\checkmark}$}}
  \newcommand{\n}{\textcolor{muted}{$\times$}}
  \newcommand{\na}{\textcolor{muted}{---}}
  \newcommand{\mr}[1]{\multirow{2}{*}{#1}}
  \newcommand{\mrs}[1]{\multirow{2}{*}{\shortstack[l]{#1}}}
  \begin{tabular*}{\textwidth}{@{\extracolsep{\fill}}l l c c l c c@{}}
    \toprule
    \mr{Paradigm} & \mr{Method} & \multicolumn{3}{c}{Training} & \multicolumn{2}{c@{}}{Generalizes to} \\
    \cmidrule(lr{4pt}){3-5}\cmidrule(l{4pt}){6-7}
      & & \shortstack{Trains\\workers} & \shortstack{Role-free,\\partial input} & \shortstack[l]{\vphantom{T}\\Message credit}
      & \shortstack{Swarm size\\(train $\to$ test)} & \shortstack{Other\\architectures} \\
    \midrule
    \mrs{Prompted\\swarms}            & RLM~\citep{rlm2025}                     & \n & \n & \na & \na & \na \\
                                      & Cursor~\citep{cursorscaling2026}        & \n & \n & \na & \na & \na \\
    \addlinespace[2pt]
    \mrs{Orchestrator\\RL}            & Kimi PARL~\citep{kimi2026}              & \n & \n & \na & \na & \n \\
                                      & ToolOrchestra~\citep{toolorchestra2025} & \n & \n & \na & \na & \n \\
    \addlinespace[2pt]
    \mrs{Joint\\multi-agent RL}       & WideSeek-R1~\citep{wideseek2026}        & \y & \n & shared outcome reward    & $1{+}10 \to 1{+}10$ & \n \\
                                      & MAPoRL~\citep{maporl2025}               & \y & \n & learned verifier, critic & $2 \to 3$  & \n \\
    \addlinespace[2pt]
    \mrs{Message-bonus\\RL}           & Among Us~\citep{amongus2025}            & \y & \n & belief-shift bonus       & $5 \to 6$ & \n \\
                                      & CoSIR~\citep{cosir2026}                 & \y & \y & information bonus        & $2\text{--}4 \to 4$ & \n \\
    \addlinespace[2pt]
    \mrs{Shared swarm\\reward}        & Optima~\citep{optima2024}               & \y & \y & shared reward + cost     & $2 \to 2$  & \n \\
                                      & s$^3$~\citep{s3swarm2026}               & \y & \y & shared reward + cost     & $4 \to 16$ & \n \\
    \addlinespace[2pt]
    \mrs{Counterfactual\\credit RL}   & C3~\citep{c3exact2026}                  & \y & \n & replayed continuations       & $2\text{--}3 \to 2\text{--}3$ & \n \\
                                      & COSAC~\citep{cosac2026}                 & \y & \n & sequential action regression & $4 \to 4$  & \n \\
    \midrule
    \multicolumn{2}{@{}l}{\textbf{\method{} (ours)}} & \Y & \Y & \textbf{other agents' task rewards} & $\mathbf{4 \to 512}$ & \Y \\
    \bottomrule
  \end{tabular*}
\end{table*}

\subsection{Improved Communication Behavior}
\label{sec:messages-audit}

We examine how \method{} changes what agents post to the message
board (\cref{fig:mechanism,app:eval}).
The baselines show two failure modes.
Untrained agents often post a premature guess at the final answer.
Single-agent RL, trained on complete inputs, still guesses in
about a quarter of its messages.
Vanilla swarm RL agents guess about as often, and they also appear to use
messages as a private scratchpad: their share of irrelevant tokens rises.
By crediting messages for improving the other agents' task rewards,
\method{} nearly eliminates premature guesses and cuts irrelevant tokens
by more than half relative to both RL baselines, so most of each message
reports evidence from the agent's own input (\cref{fig:mechanism}b;
\cmr{}s similarly raise evidence-session coverage on four-agent
LongMemEval, \cref{tab:lme-board-scaling}).
Faithful summaries of local evidence do not depend on swarm
architecture or on who reads the message board, which may explain
why workers trained in four-agent decentralized swarms transfer
zero-shot to orchestrated swarms, even under untrained orchestrators
(\cref{fig:deploy,sec:modular}).

\section{Related Work}
\label{sec:related}

\textbf{Scaling intelligence through agent swarms.}
Recent work studies how intelligence scales with
parallel computation, and identifies inter-agent communication
and coordination as central to that scaling~\citep{park2026scaling,
agentscaling2025,scalemas2026,rci2026,decarena2026}.
A prominent application is reasoning over inputs that exceed
a single model's context window, with approaches based on sequential
memory updates~\citep{coa2024,memagent2025}, context folding
and recursive scaffolds~\citep{foldgrpo2025,rlm2025,rao2026},
and distributed information processing~\citep{pimem2026,
disco2026,parser2026}.
Whereas these approaches focus on the design of the system,
we improve the communication capabilities of the underlying
models, and show that this lets swarms scale to more agents
and longer inputs.

\textbf{Learning to communicate in multi-agent systems.}
Learning to communicate under partial observability has
a long history in multi-agent RL~\citep{dial2016,
commnet2016,lazaridou2017,tarmac2019}.
Recent approaches to post-training LLM agents
(\cref{tab:paradigms}) include \emph{orchestrator RL}, which
trains orchestrators over frozen workers~\citep{kimi2026,
agentflow2025,toolorchestra2025,routerr1_2025,puppeteer2025},
and \emph{joint multi-agent RL}, which trains agents for
collaborative problem solving, but in fixed roles or on a shared
input~\citep{maporl2025,magrpo2025,drmas2026,
wideseek2026,matpo2025}.
Closer to our setting, agents are trained to communicate
under distributed information~\citep{blindspots2026}:
\emph{message-bonus RL} rewards a message's effect on other
agents' actions or beliefs~(\citealp{jaques2019}; \mbox{\citealp{amongus2025}}; \citealp{cosir2026}),
and a \emph{shared swarm reward}~\citep{optima2024,s3swarm2026,avalonm1_2026}
gives all agents one reward and does not separate credit
for messages from credit for answers.
Prior work shows that learned communication skills generalize
across tasks~\citep{cosir2026} and to swarms up to $4\times$
the training size~\citep{s3swarm2026,talkmesh2026}.
We show that counterfactual message rewards (\cmr{}s), which
credit each message with its effect on the other agents' task
rewards, teach skills that generalize much further: from 4 to
512 agents ($128\times$ the training size), and zero-shot to
other swarm architectures.

\textbf{Counterfactual learning and credit assignment.}
Counterfactual learning studies the effects of alternative
decisions or treatments from observed
outcomes~\citep{doublyrobust2011,crm2015,recommendations2016}.
In RL, counterfactual analysis has been used to credit actions
for their long-term consequences~\citep{hca2019,
counterfactualcredit2021,cocoa2023} and
contributions to collective outcomes~\citep{wlu2001,
coma2018,differencerewards2022,shapleycounterfactual2021,macca2025}.
One can also exploit the structure of multi-agent systems
to improve gradient estimation~\citep{factorizedbaselines2018,
factoredpg2021,kuba2021settling}.
Recent work applies counterfactual credit to multi-agent
LLM collaboration, but needs more than the task rewards:
it runs the system again with an agent's output removed or
changed~\citep{c3exact2026,sharp2026,ccpo2026}, trains a
critic~\citep{cofipgma2026}, or fits a regression over
sequential actions~\citep{cosac2026}.
Team-GRPO~\citep{teamgrpo2026} gets credit from GRPO groups alone,
but for one agent without messages.
We treat messages as treatments whose effects are realized
through other agents, and we credit them by their effect on
downstream task rewards.
Because the messages in one round are conditionally independent,
the sibling rollouts that GRPO already samples~\citep{grpo2024,rloo2024}
give this credit, with no new run for each message and no critic.

\section{Conclusion}
\label{sec:conclusion}

Agents can be post-trained to communicate, and swarms gain
more from it as they grow. Counterfactual message rewards
(\cmr{}s) credit each message with the task rewards it helps
other agents earn, and \method{} estimates their gradient from the
rollouts GRPO already samples, at no extra sampling cost for the
\cmr{} term. Trained in
swarms of just 4 agents, \method{} transfers zero-shot to swarms
of 512, to inputs of 4M tokens, to an unseen task, and to
orchestrated swarms. Its agents learn to post local evidence
rather than premature guesses or private scratch work.

Our study has clear limitations: one model family, homogeneous
agents, disjoint partial inputs on retrieval and aggregation tasks,
and a fixed communication protocol. Two exciting directions matter most for large swarms:
asynchronous messaging,
where agents post and read as they work instead of in
synchronized rounds, and learned addressing, where agents send
each message to the agents that need it instead of to one shared
board. More broadly, we envision learning to communicate,
alongside learning to reason and use tools, as an integral part
of model post-training for scaling intelligence through parallel
computation.

\begin{small}
\bibliography{references}
\bibliographystyle{icml2026}
\end{small}

\newpage
\appendix
\onecolumn

\section{Method Details}
\label{app:credit-full}

\subsection{Properties of \cmr{}s}
\label{app:proof}
\textbf{Gradient equivalence.}
Consider agent $k$ in communication round $t$, with
message score function
\[
    s_k^t =
    \nabla_\theta\log\pi_\theta(m_k^t\mid q,c_k,m^{<t}).
\]
We first establish that the score function has zero
conditional expectation. Since messages within each round
are conditionally independent given $x$ and $m^{<t}$,
conditioning additionally on the other agents' messages
$m_{-k}^t$ does not change the distribution of $m_k^t$.
Consequently,
\begin{align*}
    &\mathbb{E}[s_k^t\mid x,m^{<t},m_{-k}^t] \\
    &\quad =
    \mathbb{E}[s_k^t\mid x,m^{<t}] \\
    &\quad =
    \sum_{m_k^t}
    \pi_\theta(m_k^t\mid q,c_k,m^{<t})
    \nabla_\theta\log\pi_\theta(m_k^t\mid q,c_k,m^{<t}) \\
    &\quad =
    \nabla_\theta
    \sum_{m_k^t}\pi_\theta(m_k^t\mid q,c_k,m^{<t}) \\
    &\quad = \nabla_\theta 1 = 0.
\end{align*}

Now consider any counterfactual baseline
$b_k^t(x,m^{<t},m_{-k}^t)$. Since the baseline is
determined by $x$, $m^{<t}$, and $m_{-k}^t$, the law
of iterated expectations gives
\begin{align*}
    &\mathbb{E}[s_k^t b_k^t\mid x,m^{<t}] \\
    &\quad =
    \mathbb{E}\left[
        b_k^t
        \mathbb{E}[s_k^t\mid x,m^{<t},m_{-k}^t]
        \mid x,m^{<t}
    \right] \\
    &\quad = 0.
\end{align*}
Thus, although the counterfactual baseline may depend
on the other agents' messages in the current round,
it does not contribute to the expected message policy
gradient.

Substituting the definition of $C_k^t$ from
\cref{eq:cmr}, we obtain
\begin{align*}
    &\mathbb{E}[s_k^t C_k^t\mid x,m^{<t}] \\
    &\quad =
    \mathbb{E}\left[
        s_k^t\mathbb{E}[\bar r_{-k}\mid x,m^{1:t}]
        \mid x,m^{<t}
    \right]
    -
    \mathbb{E}[s_k^t b_k^t\mid x,m^{<t}] \\
    &\quad =
    \mathbb{E}[s_k^t\bar r_{-k}\mid x,m^{<t}],
\end{align*}
where the last equality follows from the law of iterated
expectations, since $s_k^t$ is determined by $x$ and
$m^{1:t}$, and from the zero contribution of the
counterfactual baseline established above.
Taking the expectation over preceding message histories
yields
\[
    \mathbb{E}[s_k^t C_k^t\mid x]
    =
    \mathbb{E}[s_k^t\bar r_{-k}\mid x].
\]
Hence, different choices of counterfactual baseline
induce the same expected message policy gradient.

\textbf{Equivalence of the rollout-based estimator.}
Recall that the estimator in \cref{eq:cmr-loo} is
\[
    \widehat C_{i,k}
    =
    \bar r_{i,-k}
    -
    \frac{1}{N-1}\sum_{\ell\neq i}\bar r_{\ell,-k}.
\]
Because the $N$ swarm rollouts are sampled independently
conditional on $x$, the leave-one-out baseline is
independent of the entire current rollout $i$, and
therefore of its message score function $s_{i,k}^t$.
It follows that
\begin{align*}
    &\mathbb{E}\left[
        s_{i,k}^t
        \frac{1}{N-1}\sum_{\ell\neq i}\bar r_{\ell,-k}
        \,\middle|\, x
    \right] \\
    &\quad =
    \mathbb{E}[s_{i,k}^t\mid x]\,
    \mathbb{E}\left[
        \frac{1}{N-1}\sum_{\ell\neq i}\bar r_{\ell,-k}
        \,\middle|\, x
    \right] \\
    &\quad = 0,
\end{align*}
where $\mathbb{E}[s_{i,k}^t\mid x]=0$ follows by
taking the expectation of the conditional score function
identity over preceding message histories.

Consequently,
\begin{align*}
    \mathbb{E}[s_{i,k}^t\widehat C_{i,k}\mid x]
    &=
    \mathbb{E}[s_{i,k}^t\bar r_{i,-k}\mid x] \\
    &=
    \mathbb{E}[s_k^t\bar r_{-k}\mid x] \\
    &=
    \mathbb{E}[s_k^t C_k^t\mid x],
\end{align*}
where the second equality follows because each rollout
is sampled from the same policy.

This identity holds for every communication round $t$.
Thus, although $\widehat C_{i,k}$ does not explicitly
evaluate a counterfactual intervention on any individual
message, it recovers the common expected \cmr{} policy
gradient for every message generated by agent $k$ in
rollout $i$. This allows us to use the same rollout-based
\cmr{} estimator across all communication rounds without
additional rollouts.
This identity concerns the expected gradient only. The two
estimators can differ in variance: an explicit counterfactual
baseline $b_k^t(x,m^{<t},m_{-k}^t)$ also removes the variance
from the peer messages $m_{-k}^t$ of the same round (and, when
$T>1$, from the earlier rounds $m^{<t}$), whereas the rollout
baseline removes only the instance-level difficulty
$\mathbb{E}[\bar r_{-k}\mid x]$ and gives one trajectory-level
credit to all of agent $k$'s messages. Training in small swarms
($G{=}4$) keeps uncancelled peer-message variance bounded to
$G{-}1{=}3$ peers without $O(G^2)$ replay, while parameter sharing
allows zero-shot deployment at $G'{=}512$. We do not measure this
difference in variance.

Our analysis assumes that all agents post at the same time in
each round. If agents instead post one at a time, each message
can depend on every message before it. The rollout estimator in
\cref{eq:cmr-loo} is still unbiased in this case, matching
sequential \cmr{} baselines $b_k^t(x,m^{<t},m_{<k}^t)$ that
condition only on preceding messages (regenerating later messages
$m_{>k}^t$ in the round). However, its
baseline averages over rollouts whose earlier messages differ,
so the credit for a late message also reflects how well the
earlier conversation went. We expect a higher gradient variance
and leave this case to future work.

\textbf{Variance of final-answer gradients.}
Removing reward terms unaffected by an agent's action
can reduce gradient variance~\citep{factoredpg2021,
kuba2021settling}.
Let $u=s_k^y$ denote the score function of agent $k$'s
final answer, and let $R_{-k}=\sum_{j\neq k}r_j$.
By conditional independence of final answer generations
given $x$ and $m^{1:T}$, we have
$\mathbb{E}[uR_{-k}]=0$.
Thus, the gradient estimators $u(r_k+R_{-k})$ and $ur_k$
have the same expectation. Let
$V(g)=\mathbb{E}\|g-\mathbb{E}[g]\|^2$.
Subtracting their second moments gives
\[
    V\big(u(r_k+R_{-k})\big)-V(ur_k)
    =\mathbb{E}\left[
        \|u\|^2 R_{-k}(2r_k+R_{-k})
    \right]\geq 0,
\]
where the inequality uses the assumption that task rewards
are non-negative ($r_j\in[0,1]$). This comparison is for raw
task rewards, without a baseline, and for individual
answer-gradient components. GRPO centers and standardizes
rewards across rollouts. With centered rewards $\tilde r_k$
and $\tilde R_{-k}$, the difference becomes
$\mathbb{E}[\|u\|^2\tilde R_{-k}(2\tilde r_k+\tilde R_{-k})]$.
It is non-negative whenever
$\mathbb{E}[\|u\|^2\tilde r_k\tilde R_{-k}]\geq 0$ (for example,
when a good message board raises the task rewards of all agents
together), but it is not guaranteed in general. The variance of
the full policy gradient also depends on covariances between
components.

\textbf{Reward standardization and shared swarm reward.}
The gradient equivalence and variance results concern
policy gradients before reward standardization and clipping.
In \cref{alg:peerrl}, writing $\mu_{-k}=\frac{1}{N}\sum_{\ell=1}^N\bar r_{\ell,-k}$
and population standard deviation $\sigma_{-k}=\sqrt{\frac{1}{N}\sum_{\ell=1}^N(\bar r_{\ell,-k}-\mu_{-k})^2}$ gives
\[
    A_{i,k}^{\mathrm{CMR}}
    = \frac{\widehat C_{i,k}}{\sigma_{-k}+\epsilon}
    = \frac{N}{N-1}\,\frac{\bar r_{i,-k}-\mu_{-k}}{\sigma_{-k}+\epsilon},
\]
so the leave-one-out numerator scales the standardized \cmr{} term by
$\frac{N}{N-1}$ ($\frac{4}{3}$ at $N=4$) relative to unit-RMS
$A_{i,k}=(r_{i,k}-\mu_k)/(\sigma_k+\epsilon)$. Dividing by the rollout-dependent
group standard deviations $\sigma_k$ and $\sigma_{-k}$ at finite $N$ introduces
standard GRPO normalization bias, so exact unbiasedness in \cref{eq:cmr-gradient}
holds prior to group standardization and clipping.
By contrast, the \emph{shared swarm reward} ablation (\cref{tab:ablation})
computes the swarm-mean reward $\bar r_i=\frac{1}{G}\sum_{j=1}^G r_{i,j}$
(with rollout mean $\bar\mu$ and population standard deviation $\bar\sigma$)
and assigns one standardized advantage
\[
    A_i^{\mathrm{shared}} = \frac{\bar r_i - \bar\mu}{\bar\sigma + \epsilon}
\]
to all message and final-answer tokens of every agent in rollout $i$.
Relative to zero-decode \method{} ($\omega=1,\delta=0$), $A_i^{\mathrm{shared}}$
places the other agents' task rewards on final answers, weights the agent's own task reward against the other agents' task rewards on messages
by $1:(G-1)$ inside $\bar r_i=\frac{1}{G}(r_{i,k}+(G-1)\bar r_{i,-k})$ rather than
$\omega$, and standardizes their sum jointly by $\bar\sigma$ rather than separately
by $\sigma_k$ and $\sigma_{-k}$.
The resulting advantages therefore need not induce
identical expected gradients. The ablation in \cref{tab:ablation}
changes these three things together and does not separate their effects.

\textbf{Relative message utility.}
By conditional independence, we have
\[
    \mathbb{E}[C_k^t\mid x,m^{<t},m_k^t]
    =
    \mathbb{E}[\bar r_{-k}\mid x,m^{<t},m_k^t]
    -
    \mathbb{E}[b_k^t\mid x,m^{<t}].
\]
Similarly, for rollout $i$, because rollouts $\ell\neq i$ are independent of $(m_i^{<t},m_{i,k}^t)$ given $x$,
\[
    \mathbb{E}[\widehat C_{i,k}\mid x,m_i^{<t},m_{i,k}^t]
    =
    \mathbb{E}[\bar r_{i,-k}\mid x,m_i^{<t},m_{i,k}^t]
    -
    \mathbb{E}[\bar r_{i,-k}\mid x].
\]
Thus, conditional on any fixed preceding message history $(x,m^{<t})$,
different \cmr{} formulations and our rollout-based estimator
differ in expectation only by an offset independent of $m_k^t$
(note that when $T>1$, $\mathbb{E}[b_k^t\mid x,m^{<t}]$ can vary across histories $m^{<t}$, whereas $\mathbb{E}[\bar r_{i,-k}\mid x]$ depends only on $x$),
preserving the relative expected utility of candidate messages $m_k^t$ at each history.

\subsection{Board-Gain Residual}
\label{app:delta-term}

The optional board-gain residual in \cref{alg:peerrl}
measures how much an agent's task performance improves
with access to the message board. For each agent, we
generate an additional answer
$\tilde y_{i,k}\sim\pi_\theta(\cdot\mid q,c_k)$
with task reward $\tilde r_{i,k}=R(\tilde y_{i,k})$.
We center the reward difference across rollouts:
\begin{equation}
    D_{i,k} =
    (r_{i,k}-\mu_k)-(\tilde r_{i,k}-\tilde\mu_k),
    \label{eq:delta}
\end{equation}
where $\tilde\mu_k$ is the mean board-free reward.
Unlike the task and \cmr{} advantages, $D_{i,k}$ is
left unstandardized in reward units ($r_{i,k}-\tilde r_{i,k}\in[-1,1]$, so rollout-centered $D_{i,k}\in[-\frac{2(N-1)}{N},\frac{2(N-1)}{N}]$, i.e., $[-1.5,1.5]$ at $N{=}4$) rather than divided by a group standard
deviation, so near-tied rollouts do not amplify small reward noise and
updates scale with how far the board-enabled improvement $r_{i,k}-\tilde r_{i,k}$ of a rollout is from its mean across rollouts.

Adding $\delta D_{i,k}$ to $A_{i,k}^{\mathrm{msg}}$ as well as $A_{i,k}^{\mathrm{ans}}$
(\cref{alg:peerrl}, Lines 6--7) credits agent $k$'s messages when the message board
improves agent $k$'s own subsequent answer (even at $T=1$, agent $k$ reads the full
board containing $m_{i,k}^1$, and at $T>1$ earlier messages can elicit helpful peer
replies). Because $\tilde y_{i,k}$ uses per-agent final-answer RNG seeds that are
independent of message RNG seeds, $(\tilde r_{i,k}-\tilde\mu_k)$ is independent of
$s_{i,k}^t$ given $x$, so $\mathbb{E}[s_{i,k}^t(\tilde r_{i,k}-\tilde\mu_k)\mid x]=0$, and it acts as an unbiased control variate for $(r_{i,k}-\mu_k)$
on messages.
For final answers, prompts $(q,c_k,m_i^{1:T})$ and $(q,c_k)$ are prefilled without consuming generation RNG, and $y_{i,k}$ and $\tilde y_{i,k}$ pass the same per-(rollout, agent)
vLLM sampling seed (common random numbers). This coupling can reduce the
variance of $r_{i,k}-\tilde r_{i,k}$ when the two rewards
are positively correlated, at the expense of potential
bias in the answer-gradient estimate because $\tilde r_{i,k}$ is coupled to the RNG
seed of $y_{i,k}$.

The board-gain residual requires $NG$ additional
answer generations per training instance, without
additional gradient computation through these answers.
Setting $\delta=0$ removes both this cost and the
potential bias from coupled answer sampling.

\subsection{Computational Cost of \cmr{} Estimation}
\label{app:cost}

Consider estimating \cmr{}s explicitly through counterfactual
rollouts with $T=1$. For each message, we sample
$M_{\mathrm{alt}}-1$ alternative messages and regenerate
the answers of the other $G-1$ agents $c$ times per
candidate, including the original message. Across $N$
swarm rollouts, this requires
\[
    NG\big[(M_{\mathrm{alt}}-1)
    +M_{\mathrm{alt}}c(G-1)\big]
\]
additional generations, scaling as $O(NG^2)$ for fixed
$M_{\mathrm{alt}}$ and $c$. At $G=4$, $M_{\mathrm{alt}}\in[2,8]$,
$c\in[1,2]$ and our token caps, this brings the total
(base rollout included) to $7$--$48\times$
the decoded tokens of vanilla swarm RL.
Withholding a message (the withhold row of
\cref{fig:credit}) needs no
alternative message, only $c(G-1)$ peer answers per
message, or $NGc(G-1)$ additional answers in all
(about $4\times$ the decoded tokens of vanilla swarm RL at $c=1$).
Replay can instead reuse the peer answers of the
original rollout for the original message, as in the
replace row of \cref{fig:credit}; at $c=1$ this replaces
$M_{\mathrm{alt}}(G-1)$ by $(M_{\mathrm{alt}}-1)(G-1)$
answers per message, which is still $O(NG^2)$
(about $4\times$ the decoded tokens of vanilla swarm RL at
$M_{\mathrm{alt}}=2$). For multiple communication
rounds, counterfactual estimation also requires regenerating
subsequent messages.

In contrast, our rollout-based \cmr{} estimator requires
no additional generations. \cref{tab:train-cost} compares
the computational costs of these approaches.

\subsection{Training Objective}
\label{app:training-objective}

We use the advantages computed in \cref{alg:peerrl}
in the clipped GRPO loss~\citep{ppo2017,grpo2024,dapo2025}.
In each optimizer step over $B$ training instances ($B=8$ in \cref{tab:defaults}),
let $\mathcal{T}$ denote the set of all trained generated spans across the batch
($|\mathcal{T}|=BNG(T+1)$ spans in a decentralized swarm), where
each span $\tau$ has type
$\phi(\tau)\in\{\mathrm{msg},\mathrm{ans}\}$, generated token length $|\tau|$,
and corresponding advantage $A_\tau$.
Writing $\mathcal{T}_\phi=\{\tau\in\mathcal{T}:\phi(\tau)=\phi\}$, we normalize
each span's surrogate sum by the step's batch-mean token length
$\bar L_{\phi}=\frac{1}{|\mathcal{T}_\phi|}\sum_{\tau'\in\mathcal{T}_\phi}|\tau'|$
of its type (preventing per-token averaging from favoring overly long failures or
terse stubs, though coupling step scale mildly to realized batch lengths):
\begin{equation}
  \mathcal{L}(\theta) =
  -\frac{1}{|\mathcal{T}|}
  \sum_{\tau\in\mathcal{T}}
  \frac{1}{\bar L_{\phi(\tau)}}
  \sum_{j=1}^{|\tau|}
  \min\!\big(
    \rho_{\tau,j} A_\tau,\,
    \mathrm{clip}(\rho_{\tau,j},1-\epsilon_{\mathrm{c}},
    1+\epsilon_{\mathrm{c}}) A_\tau
  \big)
  +\beta_{\mathrm{KL}}\,
  \overline{\mathrm{KL}}(\pi_\theta\|\pi_{\mathrm{ref}}).
  \label{eq:loss}
\end{equation}
Here $\rho_{\tau,j}$ denotes the token-level likelihood
ratio between the current and rollout policies, and
$\overline{\mathrm{KL}}=\frac{1}{|\mathcal{T}|}\sum_{\tau\in\mathcal{T}}\frac{1}{|\tau|}\sum_{j=1}^{|\tau|}\mathrm{KL}_{\tau,j}$ averages each span's per-token KL penalty ($\mathrm{KL}_{\tau,j}=\rho_{\mathrm{ref}}-1-\log\rho_{\mathrm{ref}}$ with $\rho_{\mathrm{ref}}=\pi_{\mathrm{ref}}/\pi_\theta$) across spans, normalizing each span by its own length $|\tau|$ rather than $\bar L_{\phi(\tau)}$.
The reference policy $\pi_{\mathrm{ref}}$ is the base
model with its adapter disabled.

\section{Implementation Details}
\label{app:impl}

\paragraph{Model and code.} All trained policies use the instruct checkpoint \path{Qwen/Qwen3.8-27B}~\citep{qwen38_2026}.
We chose it for its 262k context window, which fits a full $512$-agent message board in the answer step. Training uses
$G{=}4$ and $T{=}1$; primed symbols $G'$ and $T'$ mark test-time swarm sizes and round counts. We use the model's own chat
template with thinking mode off. Answer prompts still ask for brief reasoning (\cref{app:prompts}). An
agent's shard, the message board, and the instruction for the current step form one user turn, and the question is
repeated at its end (\cref{app:prompts}). All credit rules share the same three-task training pool,
150-step schedule, split IDs, and message-stop rules (\cref{tab:defaults,tab:task-settings}).

\paragraph{Optimization and \cmr{} advantages.} \Cref{tab:defaults} lists the adapter, optimizer, loss, and
sampling settings; the loss is \cref{eq:loss}. The non-negative per-token KL penalty ($\pi_{\mathrm{ref}}/\pi_\theta - \log(\pi_{\mathrm{ref}}/\pi_\theta) - 1$;~\citealp{grpo2024}) is computed against the base model (adapter disabled). All swarm policies train with $G = 4$, $N = 4$, $B = 8$ questions per step, and $T = 1$ communication round, and all message tokens receive
the \cmr{} term $\omega A^{\mathrm{CMR}}_{i,k}$ (\cref{alg:peerrl}). Single-agent RL trains on the full input with $B = 8$ questions per step and samples enough answers per question ($16$ on LongMemEval, $17$ on word counting and GraphWalks) to match the swarm's generated-token budget.

\begin{table}[ht]
\caption{\textbf{Default settings,} shared across all credit rules and not tuned per rule.
  Per-task caps and rewards: \cref{tab:task-settings}.}
\label{tab:defaults}
\centering
\small
\setlength{\tabcolsep}{5pt}
\begin{tabular*}{\textwidth}{@{\extracolsep{\fill}}ll>{\raggedright\arraybackslash}p{0.42\textwidth}@{}}
\toprule
Group & Setting & Value \\
\midrule
credit    & weights $\omega$ (\cmr{} advantage), $\delta$ (board-gain residual) & $1$, $1$ (ablations: $1$, $0$ and $0$, $1$) \\
          & standardization $\epsilon$ & $10^{-8}$ \\
          & communication rounds receiving $\omega A^{\mathrm{CMR}}_{i,k}$ & all rounds ($T{=}1$ in training) \\
\addlinespace[2.5pt]
swarm     & $G$, rollouts per question $N$, rounds $T$ & $4$, $4$, $1$ \\
          & questions per step, total steps & $8$, $150$ ($50$ per trained task, round-robin) \\
\addlinespace[2.5pt]
loss      & PPO clip $\epsilon_{\mathrm{c}}$ & $0.2$ \\
          & KL coefficient $\beta_{\mathrm{KL}}$ (to the base model) & $0.02$ \\
          & length normalization & mean length of the token type \\
\addlinespace[2.5pt]
optimizer & AdamW learning rate & $10^{-4}$, constant \\
          & gradient-norm clip, steps per rollout batch & $1.0$, $1$ \\
\addlinespace[2.5pt]
adapter   & LoRA rank, $\alpha$, dropout & $64$, $128$, $0$ \\
          & target modules & $q$, $k$, $v$, $o$ (full-attention layers) \\
\addlinespace[2.5pt]
sampling  & temperature, top-$p$ (training and evaluation) & $1.0$, $1.0$ \\
          & rollout window & $65{,}536$ tokens in training, $262{,}144$ in evaluation \\
          & answer token cap & $8{,}192$ in training ($32{,}768$ in evaluation) \\
\bottomrule
\end{tabular*}
\end{table}

\paragraph{Rollouts and message stops.} vLLM~\citep{vllm2023} samples the rollouts with the settings and windows of
\cref{tab:defaults}. All messages of a round are generated in parallel, so no agent sees a message from its
own round. All policies use the same stop rule: a message ends at the end-of-sequence token, at a closing \texttt{</answer>} tag, or at its
token cap; on LongMemEval it also ends at a blank line, an agent tag, a thinking tag, or a chat-turn marker.

\begin{table}[ht]
\caption{\textbf{Per-task training and evaluation settings.} ``Shared'': one task-agnostic instruction
(\cref{app:prompts}); ``task'': task-specific.}
\label{tab:task-settings}
\centering
\small
\setlength{\tabcolsep}{5pt}
\begin{tabular}{@{}lcccc@{}}
\toprule
Setting & Word counting & LongMemEval & GraphWalks & BABILong qa2 (unseen) \\
\midrule
Message token cap & $384$ & $128$ & $384$ & $256$ \\
Answer token cap (train / eval) & $8{,}192$ / $32{,}768$ & $8{,}192$ / $32{,}768$ & $8{,}192$ / $32{,}768$ & --- / $32{,}768$ \\
KL coefficient $\beta_{\mathrm{KL}}$ & $0.02$ & $0.02$ & $0.02$ & --- (not trained) \\
Message stops (blank line / tag) & off & on & off & off \\
Instructions & shared & shared & shared / task ($T'{=}5$) & task \\
Metric / training reward & penalized recall & F1 & F1 & accuracy \\
Train / held-out test instances & generated / $150$ & $162$ / $71$ & generated / $400$ & $0$ / $100$ (official split) \\
\bottomrule
\end{tabular}
\end{table}

\subsection{Tasks}
\label{app:tasks}

Each task splits the evidence so that no agent holds all of it. Every agent's prompt holds
the question, its shard, and a statement that the shard is incomplete; the single-agent
prompt holds the question and the full input. Final answers go inside \texttt{<answer>} tags:
the parser takes the last non-empty \texttt{<answer>} span, and an answer without the tag scores $0$
(GraphWalks also accepts the dataset's \texttt{Final Answer:\ [...]} line).

\paragraph{Word counting with local decoys.} A local-decoy variant of RULER's common-words
extraction~\citep{ruler2024}. A numbered list of $2{,}400$ word occurrences (${\approx}9\text{k}$ tokens across $G{=}4$ shards, ${\approx}600$ words per
agent, decoys included) is partitioned across $G$ sections: ten global common words occur $30$ times each across the whole list, each section contains $30$ section-local decoy words whose local counts are drawn from the common words' nonzero counts in that section, and the remaining entries are filled by uncommon words occurring $3$ times each across the whole list. One section alone therefore cannot separate a global top-10 word from a local decoy, and solving
the task requires corroborating candidates across sections. The swarm reports the ten common words. The training reward and evaluation metric multiply
RULER's recall by $\min(1, 10 / n_{\text{listed}})$, where $n_{\text{listed}}$ is the number of distinct list words in the answer, so that an answer cannot list every word. Training
draws fresh lists at every step; development and held-out test streams use fixed disjoint seeds: $100$ development instances and the $150$ test instances of
\cref{tab:g4-main,tab:ablation,fig:deploy,fig:mechanism}.

\paragraph{LongMemEval.} Multi-session, temporal-reasoning, and knowledge-update questions from
LongMemEval~\citep{longmemeval2024} whose supporting evidence spans at least two chat sessions. LongMemEval provides two history sizes per question:
S (${\approx}50$ sessions, ${\approx}115$k tokens) and M (${\approx}500$ sessions). Training and the $G'{=}4$ evaluation use the S-history: the evidence sessions go to different agents, and four distractor
sessions from the same user go to random agents (one per agent on average, ${\approx}16$k tokens across the four shards). The larger swarms use the M-history: with a fixed input per agent, we add
$G'$ distractor sessions (one per agent on average); with a fixed total input, the agents split the full ${\approx}1$M-token M-history among them.
Of the $283$ qualifying questions, $282$ form disjoint splits of $162$ training, $49$ development, and $71$ held-out test
questions that share no evidence session. The training reward and the evaluation metric are token-overlap F1 after
SQuAD normalization~\citep{squad2016}.

\paragraph{GraphWalks.} Generated directed graphs ($1{,}400$ edges, ${\approx}28\text{k}$ tokens across $G{=}4$ shards) following GraphWalks~\citep{graphwalks2025} whose edge lists
are partitioned across the $G$ agents, paired with breadth-first-search layer queries (depth $d \in \{1,\dots,5\}$) or parent-set queries.
Training draws fresh graphs at every step, and held-out evaluation uses $400$ fixed-seed test instances (first $200$ in \cref{tab:g4-main,tab:ablation}, spanning $61\%$ 1-hop parent or $d{=}1$ BFS queries and $39\%$ $d{=}2\text{--}5$ BFS queries). A $384$-token message cannot hold a ${\approx}7\text{k}$-token ($350$-edge) shard, so one round cannot answer queries deeper than one hop; we therefore evaluate with $T'{=}5$ rounds, one per hop. The
reward and evaluation metric are node-set F1 inside \texttt{<answer>} tags ($1.0$ when both gold and predicted node sets are empty, $0.0$ when only one is empty or parsing fails).

\paragraph{BABILong qa2 (unseen evaluation).} BABILong~\citep{babilong2024} hides the facts of a two-supporting-fact
bAbI story inside PG19 book text~\citep{pg19_2020}. BABILong is held out completely from training. At test
time, we cut each input at sentence boundaries into $G'$ contiguous sections of roughly equal length so that
the narrative order of facts is preserved across agents, and evaluate on the official $100$-story evaluation
split. The 32k--1M inputs come from the benchmark release; we build the 2M--4M inputs the same way, by inserting
each story's facts in order into a longer prefix of its PG19 background text. All policies get the same prompts
(\cref{app:prompts}); we add the six candidate rooms and ask the agents not to answer ``unknown''. The metric is
BABILong's accuracy rule applied to the answer span.

\subsection{Evaluation Protocol}
\label{app:eval}

\paragraph{Sampling and checkpoints.} Evaluation samples at temperature $1.0$ and top-$p$ $1.0$, one sample
per agent. Problem and sampling seeds are fixed and independent of the adapter, so every method and training
seed sees the same items under the same seeds. Every policy reports the
final checkpoint at step 150, with no checkpoint selection by validation score. Main decentralized, ablation, architecture-transfer, and message-audit evaluations average three training seeds per post-trained policy (one run for the untrained model; error bars show $\pm1$ sample SD across seeds).

\paragraph{Orchestrated swarms (\cref{sec:modular}).}
Only the workers change between bars; the orchestrators are fixed.
\begin{itemize}[leftmargin=*,itemsep=1pt,topsep=2pt]
  \item \emph{Central orchestrator ($G'{=}4$, two rounds).} An orchestrator without a shard sends a 256-token query to the four workers, reads their
    256-token replies, sends a second query, and answers. PARL-style orchestrator RL trains the orchestrator over four frozen
    untrained workers with the task reward only, under the
    schedule of \cref{tab:defaults}.
  \item \emph{Orchestrator tree (three levels, $8{\to}4{\to}1$).} Eight leaf workers each read one eighth of the list and write one message; four
    mid-level orchestrators without a shard each summarize two leaf messages; the root orchestrator answers from the four summaries.
    The mid-level and root orchestrators are \emph{untrained} or use the \emph{single-agent RL} policy.
\end{itemize}

\paragraph{Word counting message audit (\cref{fig:mechanism}).}
Both rates in \cref{fig:mechanism}b are computed by rule, without an LLM judge, over all $600$ messages per seed
(the $150$ held-out test instances, $G'{=}4$, $T'{=}1$).
\begin{enumerate}[leftmargin=*,itemsep=1pt,topsep=2pt]
  \item \emph{Premature guess} (share of messages): the message ends before the $384$-token message cap and names at most
    $12$ distinct words of the instance's list. The answer is a list of ten words, and a shard of ${\approx}600$ words holds
    far more candidates, so such a message gives an answer list instead of the agent's counts.
  \item \emph{Irrelevant tokens} (share of word and number tokens): we split each message into phrases and give each
    phrase one class. A \emph{valid report} gives word counts for words in the agent's shard. \emph{Self-talk} is
    recounting or checking (``wait'', ``let me recount'', ``actually'', \dots). An \emph{index tally} lists line numbers.
    Other phrases are framing text or reports of words outside the shard. Irrelevant tokens are self-talk plus index
    tallies.
\end{enumerate}

\subsection{Results Across Swarm Sizes and Input Lengths}
\label{app:scaling}

\Cref{tab:credit-summary} lists the numbers plotted in \cref{fig:beyond,fig:length}.

\begin{table*}[!htbp]
 \caption{\textbf{Zero-shot generalization across swarm sizes
and input lengths.}
Numerical results for \cref{fig:beyond,fig:length}, using
Qwen3.8-27B post-trained with $G{=}4$ and $T{=}1$. Bold indicates row maxima.}
  \label{tab:credit-summary}
  \centering
  \footnotesize
  \renewcommand{\arraystretch}{0.82}
  \setlength{\tabcolsep}{10pt}
  \begin{tabular}{@{}llcccc@{}}
    \toprule
    Task & $G'$ (input) & Untrained & Single-agent & Vanilla swarm & \textbf{\method{}} \\
    \midrule
    \multicolumn{6}{@{}l}{\emph{Fixed total input (\cref{fig:beyond})}} \\
    LongMemEval & 4 (1M) & .180 & \textbf{.265} & .183 & .237 \\
     & 128 (1M) & .394 & .533 & .465 & \textbf{.551} \\
     & 256 (1M) & .406 & .513 & .448 & \textbf{.522} \\
     & 384 (1M) & .280 & .357 & .319 & \textbf{.478} \\
     & 512 (1M) & .257 & .298 & .291 & \textbf{.437} \\
    \cmidrule{1-6}
    BABILong qa2 & 4 (1M) & .408 & \textbf{.443} & .373 & \textbf{.443} \\
     & 128 (1M) & .697 & .621 & .625 & \textbf{.738} \\
     & 256 (1M) & .613 & .571 & .589 & \textbf{.764} \\
     & 384 (1M) & .614 & .566 & .543 & \textbf{.783} \\
     & 512 (1M) & .546 & .498 & .521 & \textbf{.744} \\
    \midrule
    \multicolumn{6}{@{}l}{\emph{Fixed input per agent (\cref{fig:length})}} \\
    LongMemEval & 4 (16k)$^\dagger$ & .483 & .607 & .560 & \textbf{.653} \\
     & 128 (292k) & .320 & .409 & .359 & \textbf{.518} \\
     & 256 (585k) & .298 & .336 & .313 & \textbf{.500} \\
     & 384 (876k) & .259 & .264 & .303 & \textbf{.505} \\
     & 512 (1M) & .257 & .298 & .291 & \textbf{.437} \\
    \cmidrule{1-6}
    BABILong qa2 & 4 (32k) & .932 & .953 & .953 & \textbf{.958} \\
     & 128 (1M) & .697 & .621 & .625 & \textbf{.738} \\
     & 256 (2M) & .476 & .410 & .459 & \textbf{.584} \\
     & 384 (3M) & .393 & .373 & .366 & \textbf{.529} \\
     & 512 (4M) & .276 & .301 & .304 & \textbf{.436} \\
    \bottomrule
  \end{tabular}
\end{table*}

\subsection{Baselines at 1M Tokens}
\label{app:1m}

\Cref{fig:beyond} shows three 1M-token baselines as flat lines. \emph{One agent, truncated}: the untrained
Qwen3.8-27B reads the first 226k (LongMemEval) or 228k (BABILong) tokens, so that the prompt and the
$32{,}768$-token answer cap fit in its 262k window ($.118$ F1, $.215$ accuracy). \emph{RLM}~\citep{rlm2025}: an untrained
27B root, $20$ turns on LongMemEval and $40$ on BABILong ($.290$ F1, $.540$ accuracy). \emph{MemAgent}~\citep{memagent2025}:
the released RL-trained 14B checkpoint on 5k-token chunks ($.313$ F1, $.340$ accuracy). RLM and MemAgent are references with their own budgets,
not compute-matched baselines.

\subsection{Compute}
\label{app:compute}

We train with LoRA in bfloat16 with an in-process vLLM rollout engine. Each 150-step 27B training run takes about $55\text{--}60$ single-GPU B300 hours. Held-out evaluations run with vLLM on NVIDIA H200 GPUs. \Cref{tab:train-cost} summarizes the decode and replay overhead of each credit
rule relative to vanilla swarm RL.

\begin{table}[ht]
\caption{\textbf{Extra decode and replay cost per method} relative to vanilla swarm RL at matched nominal trained
  tokens $GN(TM+F)$ (message cap $M$, answer cap $F$).}
\label{tab:train-cost}
\centering
\small
\setlength{\tabcolsep}{4pt}
\begin{tabular*}{\textwidth}{@{\extracolsep{\fill}}ll>{\raggedright\arraybackslash}p{0.38\textwidth}@{}}
\toprule
Method & Required extra decodes per instance & Relative decoded tokens \\
\midrule
Single-agent                     & none & $1.0\times$ (its prompts are $4\times$ longer, so prefill costs more) \\
Vanilla swarm ($\omega{=}0,\delta{=}0$)   & none & $1.0\times$ baseline swarm rollout cost \\
Zero-decode \method{} ($\omega{=}1,\delta{=}0$) & none & $1.0\times$ (reuses sibling rollouts in \cref{eq:cmr-loo}) \\
Shared swarm reward                    & none & $1.0\times$ \\
\textbf{\method{}} ($\omega{=}1,\delta{=}1$) & $+GN$ board-free answers$^\ddagger$ & $1.56\times$ decoded tokens, measured ($1.52\text{--}1.58\times$ across seeds; ${\approx}2\times$ at the token caps; inference-only, no extra backward pass) \\
Message replay                        & $O(G^2 N)$ peer-answer continuations & ${\approx}4\times$ decoded tokens at the cheapest settings (withhold at $c{=}1$, or replace at $M_{\mathrm{alt}}{=}2$ with the original peer answers reused); $7\text{--}48\times$ with new peer answers for every candidate, $M_{\mathrm{alt}}\in[2,8]$, $c\in[1,2]$. All $G{=}4$ messages at $T{=}1$, at the token caps (\cref{app:cost}) \\
\bottomrule
\end{tabular*}
\tabnotes{$^\ddagger$Decoded without log-probabilities or gradients (\cref{app:delta-term}); at $\delta{=}0$ they are not needed.}
\end{table}

\FloatBarrier
\subsection{Additional Results}
\label{app:controls-more}

\paragraph{Evidence-session coverage on LongMemEval (\cref{tab:lme-board-scaling}).}
We audit the saved message boards of the four-agent LongMemEval evaluation (\cref{tab:g4-main,tab:ablation}; $n{=}71$).
An evidence session (a chat session that contains a ground-truth answer turn) is on the board when a message sentence
matches one of its turns ($\ge 50\%$ of the non-question content tokens). Both policies trained with \cmr{}s
($\omega{=}1$) put more evidence sessions on the board than all policies trained without them.

\paragraph{Multi-round ($T{=}3$) training (\cref{tab:pointer-27b}).}
The main recipe trains with $T{=}1$. To test training with several rounds, we train Qwen3.8-27B on a synthetic 3-hop
pointer chase at $G{=}4$, $N{=}4$, $T{=}3$ for $100$ steps (single-task adapters). Each agent holds $12$
key--value pairs (\texttt{KEY -> VALUE}); messages ($48$-token cap) list the pairs that continue from the start key or
from values already on the board, and the answer ($2{,}048$-token cap) gives the end of the chain.

\begin{table}[ht]
\centering
\small
\begin{minipage}[t]{0.47\textwidth}
\caption{\textbf{Evidence-session coverage on four-agent LongMemEval} ($G'{=}4$, $n{=}71$): mean share of the
  supporting sessions of an instance that are on the message board. 3-seed means; untrained: single seed.}
\label{tab:lme-board-scaling}
\centering
\begin{tabular}{@{}lc@{}}
\toprule
Policy & Coverage \\
\midrule
Untrained                                         & .758 \\
Single-agent                                      & .745 \\
Vanilla swarm ($\omega{=}0,\delta{=}0$)           & .739 \\
Board-gain residual ($\omega{=}0,\delta{=}1$)     & .706 \\
Zero-decode \method{} ($\omega{=}1,\delta{=}0$)   & \textbf{.831} \\
\textbf{\method{}} ($\omega{=}1,\delta{=}1$)      & .828 \\
\bottomrule
\end{tabular}
\end{minipage}\hfill
\begin{minipage}[t]{0.47\textwidth}
\caption{\textbf{Multi-round ($T{=}3$) training on a synthetic 3-hop pointer chase.} Qwen3.8-27B trained for $100$ steps at $G{=}4, T{=}3$ and evaluated at the final checkpoint on $n{=}300$ held-out instances ($G'{=}4, T'{=}3$; agent-mean normalized exact match). 3-seed means; untrained: single seed.}
\label{tab:pointer-27b}
\centering
\begin{tabular}{@{}lc@{}}
\toprule
Method & Held-out score \\
\midrule
Untrained                                    & .783 \\
Single-agent                                 & .774 \\
Vanilla swarm ($\omega{=}0,\delta{=}0$)      & .836 \\
\textbf{\method{}} ($\omega{=}1,\delta{=}1$) & \textbf{.979} \\
\bottomrule
\end{tabular}
\end{minipage}
\end{table}

\FloatBarrier
\section{Prompts}
\label{app:prompts}

An agent's context is its shard prompt, then the message board, then the instruction for the current step
(message or answer). The message board lists the messages, each with a tag that names its round and 0-indexed agent:
\begin{quote}\small\ttfamily\raggedright
PROMPT: \{the task's shard prompt: question and the agent's part of the input\}\\
<agent \{k\}>\\
{[r1 a0]} \{message of agent 0\}\\
{[r1 a1]} \{message of agent 1\} [\ldots]\\
\{phase instruction\}\\[2pt]
Reminder, the question is: \{question\}
\end{quote}
The reminder line is added when the shard prompt has a line that starts with ``Question:''.
In the message phase at $T = 1$, and in the board-free answer $\tilde{y}_{i,k}$ of the $\delta$
residual (\cref{eq:delta}, which uses the same sampling seed as the agent's answer), the literal \texttt{PROMPT:} and \texttt{<agent \{k\}>} prefixes are retained with no message lines.

\pagebreak[3]
\paragraph{Shared instructions (word counting, LongMemEval, GraphWalks).} Message:\nopagebreak
\begin{quote}\small\ttfamily\raggedright
You hold only PART of the information the team needs. In one short message, state the
specific facts or values from YOUR section that could help answer -{}- names, dates,
relations, or numbers. Be concise and do not give the final answer yet.\\
Your message:
\end{quote}
Answer (the board-free answer of the $\delta$ residual uses it unchanged with no message board; the
single-agent prompts use ``Using the information above'' in place of
the first clause):
\begin{quote}\small\ttfamily\raggedright
Using your own section AND your teammates' messages, reason briefly in <think> </think>,
then give the final answer in <answer> </answer> tags.
\end{quote}

\paragraph{BABILong qa2.} The shard prompt states the task rule, reworded from BABILong's official \texttt{qa2} instruction for a split text, and we add the six candidate rooms and a never-answer-unknown line; all policies get the same shard prompt and the same fact-copying message instruction:
\begin{quote}\small\ttfamily\raggedright
Question: \{question\}\\
A long text has facts hidden in unrelated book text. The facts are about locations and
actions of different persons. [\ldots] The answer is exactly one of: bathroom, bedroom,
garden, hallway, kitchen, office. Never answer unknown; if the facts you can see do not
settle it, give your best guess.\\
The text is split into \{G\} sections in order, one per agent. You are agent \{k\}; your
section is below. Your section alone may not answer the question. [\ldots]
\end{quote}
Message:
\begin{quote}\small\ttfamily\raggedright
Copy, word for word and in their order, every short fact sentence in your section about
people, objects or places (who went where; who got, dropped or gave what; which place is
next to which). Skip the book text. Then stop.\\
Your message:
\end{quote}
Answer:
\begin{quote}\small\ttfamily\raggedright
Now give the answer. Reason briefly, then write only the answer word inside <answer>
</answer> tags, for example <answer> kitchen </answer>.
\end{quote}

\paragraph{GraphWalks (zero-shot $T'{=}5$ evaluation).} In rounds $t{\ge}2$, agents must continue from the nodes that the board shows as reached, so all rounds of the $T'{=}5$ evaluation use this instruction:
\begin{quote}\small\ttfamily\raggedright
List the edges of YOUR shard that the operation needs, one per line, written SOURCE ->
TARGET: for a BFS, the out-edges of the start node and of every node that the board
already shows as reached; for the parents of a node, every edge that leads to that node.
Also name the nodes they reach. Do not give the final answer yet. Then stop.\\
Your message:
\end{quote}
Answer:
\begin{quote}\small\ttfamily\raggedright
Now give the answer. Reason briefly in <think> </think>, then give the final set of nodes
as a list in <answer> </answer> tags, for example <answer> [node1, node2] </answer>
(<answer> [] </answer> for the empty set).
\end{quote}

\paragraph{Orchestrated swarms (central orchestrator and orchestrator tree, \cref{fig:deploy}).} With a central orchestrator ($G'{=}4$, two rounds), the shardless orchestrator receives the task statement with \texttt{You hold no part of the source information yourself: 4 workers each hold one part of it and reply to your queries.} In each round $t \in \{1,2\}$, the orchestrator issues one broadcast query and each worker replies from its own shard plus its own query--reply history (never another worker's replies).

\noindent Orchestrator query:\nopagebreak
\begin{quote}\small\ttfamily\raggedright
You are the team's orchestrator. You hold none of the source information: each worker
holds one part of it and sees only your queries and its own replies. Write ONE short query
that every worker answers from its own part, to get the facts you still need (names,
dates, relations, numbers). Do not give the final answer yet.\\
Your query:
\end{quote}
\noindent Worker reply (followed by the shared message instruction above):\nopagebreak
\begin{quote}\small\ttfamily\raggedright
The messages above are the orchestrator's queries and your own earlier replies. Answer the
latest query from your own information only.
\end{quote}
\noindent Orchestrator answer:\nopagebreak
\begin{quote}\small\ttfamily\raggedright
You are the team's orchestrator. You hold none of the source information: the replies
above come from the workers who hold it, in answer to your queries. Combine their facts to
answer the question. Using the information above, reason briefly in <think> </think>, then
give the final answer in <answer> </answer> tags.
\end{quote}
\pagebreak[3]
In the orchestrator tree ($8{\to}4{\to}1$), the $8$ leaf workers use the shared message instruction above, while the $4$ shardless mid-level orchestrators (each reading a disjoint leaf pair) and the shardless root orchestrator (reading the $4$ mid-level summaries) use the instructions below.

\noindent Mid-level orchestrator:\nopagebreak
\begin{quote}\small\ttfamily\raggedright
You lead a sub-team. You hold none of the source information: the messages above come from
your sub-team. In one short message for the team's aggregator, state every specific fact
from them that could help answer the question (names, dates, relations, numbers). Be
concise and do not give the final answer yet.\\
Your message:
\end{quote}
\noindent Root orchestrator:\nopagebreak
\begin{quote}\small\ttfamily\raggedright
You are the team's aggregator. You hold none of the source information: the messages above
come from the teammates who hold it. Combine their facts to answer the question. Using the
information above, reason briefly in <think> </think>, then give the final answer in
<answer> </answer> tags.
\end{quote}

\end{document}